\pdfoutput=1
\documentclass{article}
\usepackage{arxiv}
\usepackage[T1]{fontenc}
\usepackage{microtype}
\usepackage{graphicx,booktabs,array}
\usepackage{amsmath,amssymb,mathtools,amsthm}
\usepackage[round,authoryear]{natbib}
\usepackage{xcolor}
\usepackage[font=small,labelfont=bf,labelsep=period]{caption}
\usepackage[hyperfootnotes=false,bookmarksnumbered=true,bookmarksdepth=2]{hyperref}
\definecolor{linkink}{RGB}{22,59,107}
\hypersetup{
  colorlinks=true,allcolors=linkink,
  pdftitle={Solvable Yet Lost: A Sharp Theory of Learning from Binary Rewards},
  pdfauthor={Yihao He, Keyi Li, Quanyi Li, Linying Jiang},
  pdfsubject={Preprint},
  pdfkeywords={reinforcement learning, verifiable rewards, policy gradients, prompt interference, stochastic approximation}
}
\theoremstyle{plain}
\newtheorem{theorem}{Theorem}
\newtheorem{corollary}{Corollary}[section]
\newtheorem{lemma}{Lemma}[section]
\newtheorem{proposition}{Proposition}[section]
\newcommand{\para}[1]{\par\noindent\textbf{#1.}\ }
\newcommand{\EE}{\mathbb{E}}
\newcommand{\PP}{\mathbb{P}}
\newcommand{\RR}{\mathbb{R}}

\newcommand{\Ect}{\mathbb{E}_t}

\newcommand{\ip}[2]{\langle #1,#2\rangle}
\newcommand{\norm}[1]{\lVert #1\rVert}
\newcommand{\conv}{\operatorname{conv}}
\newcommand{\dist}{\operatorname{dist}}

\newcommand{\ind}{\mathbf{1}}
\newcommand{\pass}[1]{\mathrm{pass@}#1}
\newcommand{\paperfigure}[2]{\includegraphics[width=#2]{figures/#1.pdf}}
\newcommand{\app}[1]{Appendix~\ref{#1}}
\newcommand{\thm}[1]{Theorem~\ref{#1}}
\newcommand{\secnum}[1]{Section~\ref{#1}}

\title{Solvable Yet Lost:\\A Sharp Theory of Learning from Binary Rewards}
\renewcommand{\shorttitle}{Solvable Yet Lost}
\author{Yihao He\qquad Keyi Li\qquad Quanyi Li\qquad Linying Jiang\\[3pt]
  Software College, Northeastern University, Shenyang, China\\[1pt]
  \href{mailto:heyh@mails.neu.edu.cn}{\texttt{heyh@mails.neu.edu.cn}}}
\date{December 24, 2026}
\begin{document}
\maketitle
\begin{abstract}
A policy can be updated many times on a solvable prompt and still lose it for good. Consider $P$ one-token prompts with initial success probability $1/2$ under a shared linear readout and unit features of pairwise inner product $-s/P$, where $0<s<1$. The exact mean iteration solves them all from zero, yet updating on two sampled responses with different rewards permanently loses a positive limiting fraction precisely when $s>1/2$, for any fixed positive step size. In the limit of infinite training followed by $P\to\infty$, the count equations predict $12.41\%$ lost and $0.575\%$ never updated at $s=0.9$ and jump size $1/2$. With $s=0.9$ and jump size $1/\log P$, every prompt receives at least $0.4\log P$ updates and at least $P^{0.27}$ still fail, with probability tending to one. For a finite autoregressive model with one correct answer per prompt, we give the sharp worst-case margin that guarantees almost-sure success on every prompt, including at equality.
\end{abstract}

\section{Introduction}

Suppose two prompts are jointly solvable, sampled equally often, and each answered correctly with probability $1/4$ at initialization. Each prompt requires two independent binary tokens to be correct. The tokens share a logit. The prompts share a linear readout, and their unit features have inner product $-3/4$. For each prompt drawn, sample three responses. Take a step of unit size and weight whenever the group contains both a success and a failure. There is a parameter direction along which \emph{both} success probabilities increase at every finite parameter. Yet with probability \textbf{71.79\%}, training drives one prompt's success probability to zero (Table~\ref{tab:rare}).

The cause is feedback between success and correction. Call a group with both a success and a failure \emph{mixed}. One mixed group on the first prompt makes its next success more likely and makes success on the second less likely. Below the initial success probability, each further decline makes mixed groups rarer. The prompt triggers fewer corrections and falls further behind. We say that a prompt is \emph{permanently lost} when its success probability tends to zero.

In this example the loss comes from sampling. The verifier makes no errors and the two goals are compatible. From the common zero start, the rule's exact conditional mean never loses a prompt. The loss probability is also zero if, with the same number of draws per round, only groups with exactly one success are used.

\begin{figure}[tbp]
 \centering
 \paperfigure{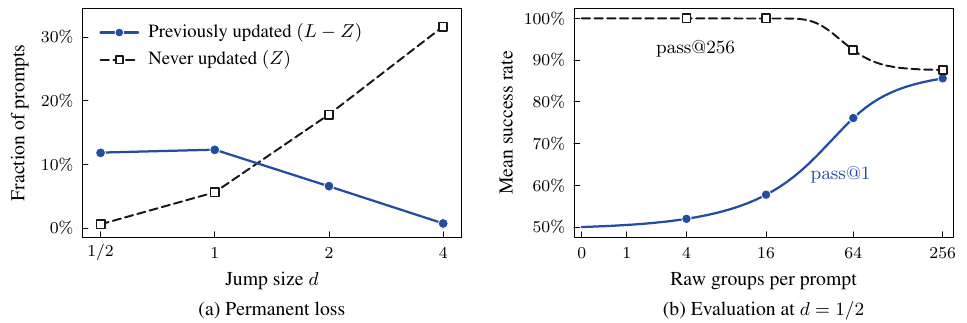}{.955\linewidth}
 \caption{For $P=4096$, $s=0.9$ and two responses, the source of permanent loss changes with the jump size. (a) At $d=1/2$, about $95\%$ of lost prompts had been updated. At $d=4$, about $98\%$ had never been updated. Lines join predictions of the count equations. Markers show means over 128 runs per setting. (b) The same equations predict opposite trends for the two evaluation budgets. Markers show means over 96 runs. The horizontal coordinate is $\log(1+\text{groups per prompt})$. See \app{sec:emp-pop}.}
 \label{fig:population}
\end{figure}

\para{A high evaluation budget can expose losses}
For a prompt with per-attempt success probability $p$, the chance of at least one success in $K$ independent evaluation attempts is $1-(1-p)^K$. Averaging over prompts defines $\pass{K}$. In \citet[Table~4]{yue}, single-attempt success on Omni-MATH-Train rose from $26.1\%$ to $42.5\%$ between GRPO steps 150 and 450, while $\pass{256}$ fell from $66.3\%$ to $64.3\%$. These are measurements at finite budgets. The debate over apparently unlearnable prompts also turns on sampling uncertainty \citep{chen,chakma}. Here we track the \emph{true} probability of a correct response on each training prompt.

\para{With many prompts, a positive fraction can be lost}
Collective loss does not need strong pairwise conflict. Consider $P$ prompts with one bit each and normalized features whose Gram matrix has diagonal one and off-diagonal $-s/P$, $0<s<1$. One update on a prompt raises its logit by $d$ and lowers every other logit by $ds/P$. At any fixed $P$ the goals are compatible. Even the largest pairwise interference vanishes as $P$ grows.

With two responses the critical value is $s=1/2$ (\thm{th:fluid}). Below it and at equality all prompts recover almost surely at every population size (\app{sec:many}). Above it a positive fraction is lost in the large population, even if $d$ is arbitrarily small but fixed. At $s=0.9$ and $d=1/2$ fewer than one in twenty of the predicted losses (Figure~\ref{fig:population}) come from prompts that were never updated. The others are \emph{late losses}, meaning permanent losses of prompts that received at least one active group.

\para{Repeated correction and recovery}
Shrinking the jump to $1/\log P$ can leave polynomially many prompts permanently lost on the very same paths where every prompt receives logarithmically many updates (\thm{th:repeated}). A large enough margin rules out loss. With one correct answer per prompt, the worst-case guarantee holds from every finite start at every fixed positive step size, including at the critical margin (\thm{th:sharp}).

\section{Related Work}\label{sec:related}
\para{Prompt-level improvement}
\citet{bar} study online outcome rewards with a linear autoregressive policy. The correct-prefix separability assumptions coincide in form. They normalize features and we normalize feature differences. Their fully online result for outcome policy gradients gives, at a uniformly random iterate with a suitable step size and sample size, probability at least the base policy's mean success minus $\delta$ of reaching likelihood at least $1-\epsilon$ on an independently drawn example. Such a bound can hold with a fixed subset of prompts losing all mass. We study a fixed finite support, actual long-run trajectories and every prompt.

\para{Interference and timing}
\citet{nguyen} quantify one-step cross-example influence. \citet{barakat} characterize gradient conflict and a decrease of $\pass{1}$ under a $\pass{k}$ step. \citet{gap} relate stagnation and convergence to a cumulative alignment signal and step-size conditions. Every instance here has a strictly improving direction at every finite state. The long-run sampling rates here depend on both the geometry and the rule. \citet{huang} analyze horizons and plateaus in compositional reasoning with a trained attention layer and shared positive transfer. Our opening example has equal lengths and admits both recovery and permanent loss.

\para{Implicit bias}
For one binary decision and an ordinary mean policy gradient, even the simplest success objective has derivative $\sigma(z)(1-\sigma(z))$ vanishing at both tails. The negative-tail condition in \citet[Assumption~2]{soudry} fails. Once the signs are positive the familiar minimum-norm geometry reappears. Establishing that entrance into this region is unavoidable, including at equality in the presence of prefix noise, is the key extra step. Realizability alone can fail to guarantee convergence in softmax bandits \citep{mei,lin}. Exponential optimization delays are also known, for example in exact tabular policy gradients \citep{li}. Neither a generic counterexample nor a large training-time lower bound identifies the exact margin, count dependence or probability of permanent loss in this process.

\para{Population limits}
Finite-time convergence to a system of count equations is a classical type of fluid limit \citep{kurtz}. \citet{benaim} give a transfer result for limit points of invariant probabilities. Our total event count grows deterministically in event time. There is no invariant probability on the finite count states, and invariance alone would not select among mixtures of escaped coordinates. Our terminal result requires uniform control of future losses and future returns on a moving count boundary.

\section{Learning from Binary Rewards}\label{sec:model}
\subsection{One Shared Policy}
There are finitely many prompts $i$ with fixed sampling probabilities $\nu_i>0$ summing to one. Prompt $i$ has a unique correct sequence of length $1\le n_i\le N$. Each position has a finite alphabet of at least two tokens. All trajectories for a prompt have the same length. A response earns one exactly when it equals the target. At a prefix $h$, the next-token distribution for $w\in\RR^D$ is
\[
 \pi_w(a\mid i,h)\ \propto\ \exp\big(\ip{\phi(i,h,a)}{w}+b(i,h,a)\big).
\]
All features and optional intercepts are fixed and finite. A frozen nonlinear encoder is allowed. Let $p_i(w)$ denote the probability of a correct response and $s_w(y\mid i)=\nabla_w\log\pi_w(y\mid i)$ the score of a response.

At the correct prefix of position $j$, subtract each alternative token feature from the correct token feature. Denote the resulting vectors by $x_{ija}$, or $x_e$ for $e=(i,j,a)$. Normalize their maximum norm to one, equivalently divide the maximum common margin by the largest difference norm. Write $\mathcal X$ for the set of differences and assume
\begin{equation}\label{eq:margin}
 \gamma=\max_{\norm u=1}\min_{e}\ip u{x_e}>0,\quad \norm{x_e}\le1,
\end{equation}
where $u$ denotes a maximizing direction, so $\ip u{x_e}\ge\gamma$ for every $e$. The success-probability gradients all have strictly positive inner product with $u$ at finite $w$. After a wrong prefix the features can point anywhere. This freedom matters for sampled updates.

\subsection{Active Groups}
At each integer round independently draw a prompt and $M\ge2$ conditionally independent on-policy responses. Let $J$ be the number of successes. For $1\le j\le M-1$ fix $c_j\ge0$, with some $c_j>0$. For a mixed group take one step
\begin{equation}\label{eq:group}
 w_{t+1}=w_t+\eta c_J(\bar s_+-\bar s_-),\qquad 0<\eta<\infty ,
\end{equation}
where the means are over the successful and unsuccessful responses in the group. Set $c_0=c_M=0$. A homogeneous group produces no update. A group with $c_J>0$ is called \emph{active}. This refers to the sampling rule even in the exceptional case of an exactly zero vector difference. There is no replay, clipping, momentum, regularization or off-policy reuse.

The minimum numbers of successes and failures needed for an active group are
\begin{equation}\label{eq:extreme}
 \ell=\min\{j:c_j>0\},\quad
 k=\min\{M-j:c_j>0\}.
\end{equation}

These minima can occur in different groups. Write $r=k/(N\ell)$. Lowercase $k$ is a training parameter throughout. Uppercase $K$ denotes the evaluation budget in $\pass{K}$.

Within-group standardization of binary rewards using the group standard deviation with divisor $M$ gives $c_j=\sqrt{j(M-j)}/M$. This is the one-step, sequence-score, on-policy version of the GRPO update~\citep{shao}. Centering without standardization gives $c_j=j(M-j)/M^2$. Both have $\ell=k=1$. Using only $J=1$ gives $\ell=1,\ k=M-1$. Its conditional mean is proportional to the gradient of $\pass{M-1}$, as shown below \citep{pk,adv}.

\subsection{The Mean Update Near Success and Failure}\label{sec:rates}
Put $W(p)=\sum_{j=1}^{M-1} c_j\binom Mj p^j(1-p)^{M-j}$. Write $f\asymp g$ for two-sided positive constant bounds uniform over $w,t$, with constants allowed to depend on the fixed instance, rule and step size. Conditioning on $J$ and using the zero mean of the score gives
\begin{align}
 \EE[\Delta w\mid i,w]
 &=\eta\frac{W(p_i)}{1-p_i}\nabla\log p_i,\label{eq:mean}\\
 W(p)&\asymp p^\ell(1-p)^k\asymp\PP(\mathrm{active}\mid p).\label{eq:bin}
\end{align}
In fact, the two conditional score means are $\nabla\log p_i$ and $-p_i\nabla\log p_i/(1-p_i)$. After dividing the polynomial $W$ by $p^\ell(1-p)^k$, the quotient is positive and continuous on the closed unit interval. For $c_1>0$ alone, \eqref{eq:mean} equals $\eta c_1 M/(M-1)$ times $\nabla[1-(1-p_i)^{M-1}]$.

On a prompt that is nearly solved, the rare event is seeing enough failures to trigger an update. On a badly missed prompt, the rare event is seeing enough \emph{complete successes}. The latter may require simultaneous success at several token positions. The two probabilities can decay at different exponential rates. This gives the number of errors tolerated by the update rule a geometric meaning.

\section{A Law for Permanent Loss}\label{sec:crowd}
\subsection{From Active Groups to Counts}
Suppose every prompt is a single binary decision, so $N=1$, with log-odds $z_i=b_i+\ip{x_i}w$ for the correct token and $\norm{x_i}\le1$. The score of a response with reward $y\in\{0,1\}$ is $(y-p_i)x_i$, so $\bar s_+-\bar s_-=(1-p_i)x_i+p_ix_i=x_i$ and \eqref{eq:group} reads $w_{t+1}=w_t+\eta c_Jx_i$.

Consider $P$ uniformly sampled one-token prompts. Let their unit vectors have every off-diagonal inner product equal to $-c$, where $c=s/P$ and $0<s<1$. Set all intercepts and $w_0$ to zero, so each prompt has success probability $1/2$. The Gram matrix has smallest eigenvalue $1-s+s/P$, bounded away from zero. Each pairwise conflict tends to zero. Use a common weight for all active counts and write $d=\eta c_j$ for the jump size at any such count $j$. In particular two responses and a standardized contrast have $d=\eta/2$. Let
\begin{align}
 h(z)&=\sum_{j:c_j>0}\binom Mj\sigma(z)^j(1-\sigma(z))^{M-j},\notag\\
 q&=\frac{k}{(k+\ell)s},\qquad \sigma(z)=(1+e^{-z})^{-1}.\label{eq:activity}
\end{align}
Count only active groups. The probability that $i$ receives the next one is proportional to $h(z_i)$. In this section $t=n/P$ after $n$ such events. With $u_i(n)$ past events on prompt $i$, its logit is
\begin{equation}
 z_i(n)=d\big((1+s/P)u_i(n)-st\big).\label{eq:logit}
\end{equation}
The limiting fraction $f_m(t)$ of prompts with $m$ events solves
\begin{align}
 h_m(t)&=h(d(m-st)),\quad H(t)=\sum_{m\ge0} f_m(t) h_m(t),\notag\\
 f_m'(t)&=\frac{f_{m-1}(t)h_{m-1}(t)-f_m(t)h_m(t)}{H(t)}.\label{eq:fluid}
\end{align}
Initially $f_m(0)=\ind_{\{m=0\}}$. The incoming term at $m=0$ is zero.

\smallskip
\begin{theorem}[Limiting fraction of losses]\label{th:fluid}
Let $L_P$ be the fraction of prompts with success tending to zero under infinite training. Let $Z_P$ be the fraction that never receive even one active group. For each fixed $s,d$ and rule as above,
\begin{align}
 (L_P,Z_P)&\xrightarrow[P\to\infty]{\PP}(L,Z),\quad Z=\lim_{t\to\infty}f_0(t),\notag\\
 L&=\sum_{m\ge0}\lim_{t\to\infty} f_m(t)=\lim_{t\to\infty}\sum_{m<st} f_m(t).\label{eq:terminal}
\end{align}
If $q\ge1$, both limits are zero and every prompt succeeds almost surely for all sufficiently large $P$. If $q<1$, then
\[
 0< Z < L < 1-q .
\]
Thus, for two responses, a positive fraction is lost precisely for $s>1/2$. In either regime the exact mean iteration from zero preserves equal logits and solves all prompts.
\end{theorem}

Train each finite population indefinitely \emph{before} taking $P\to\infty$. Whenever the limiting loss is positive, \emph{every} fixed evaluation budget has limiting average success $1-L$ after infinite training. The initial value is $1-2^{-K}$ at budget $K$. The single-attempt rate improves for $M=2$, since then $q>1/2$. The rate for all sufficiently large fixed budgets falls.

\subsection{From Finite Time to Permanent Loss}
For sufficiently large $P$, \eqref{eq:race} holds. A surviving set $G$ of size $m_G<P$ has the uniform mean as its minimum-norm point. By \thm{th:classify}, an omitted prompt must satisfy
\[
 \ell c> k(1-(m_G-1)c)/m_G
 \iff m_G/P>q(1+c).
\]
The inequality is strict since the uniform mean lies in the relative interior. For $q\ge1$ no omission is possible. For two responses the condition is $(2m_G-1)s/P>1$.

\para{Why a finite-time limit is insufficient}
For $q<1$, compact convergence (\app{ap:compact}) tells us how many prompts are on each side of the moving boundary $m=st$ at any fixed time. Success and loss concern the entire future. To pass to the training limit we must control crossings in both directions.

\emph{Can a prompt that is ahead fall behind?}
Set $X_i=(1+s/P)u_i(n)$ and let $H_n$ be the mean activity rate at event $n$. For $0<\epsilon<(1-s)/5$, the record bound \eqref{eq:record} gives
\[
 \max_{n\le\lfloor PT\rfloor}
 \left(st-\frac{\log H_n}{kd}\right)\ge(1-\epsilon)T
\]
except with probability exponentially small in $T$. At the record time, any prompt with $z_i\ge0$ and $X_i<(1-2\epsilon)T$ has activity at least $C^{-1}e^{kd\epsilon T}H_n$. Only an exponentially small fraction qualify. All other prompts with $z_i\ge0$ stay ahead until $(1-2\epsilon)T/s>T$ even without further updates. Repeating at geometrically spaced horizons keeps the total fraction at risk exponentially small.

\emph{Can a prompt that is far behind return?}
The limiting surviving fraction $g=1-L$ strictly exceeds $q$ (\app{ap:strictgap}). This gap ensures that a positive fraction of prompts have counts above any fixed cutoff $B$ but below $t/q$ by a fixed fraction of $t$, once $T$ is large. Their activity bounds the chance of selecting a low-count prompt. Each prompt can leave a given count only once. Summing \eqref{eq:charging} therefore bounds the expected number of later selections from counts at most $m_0<B$, divided by $P$, by
\[
 C_{m_0}\big(e^{-aT}+e^{-\ell d B}\big)
\]
on the starting states specified in \app{ap:terminal}. First choose $B$ large and then $T$ large. Taking $m_0=0$ controls the never-updated fraction. Letting $m_0$ grow controls all finite counts, which correspond exactly to permanent losses.

\para{Balanced interactions of either sign}
The row totals govern the limiting fractions even when some pairs help each other. Corollary~\ref{cor:regular} gives the same limiting fractions for off-diagonal entries $-a_{ij}/P$ with $a_{ij}=a_{ji}$, $a_{ii}=0$ and
\[
 |a_{ij}|\le b<1,\qquad
 \max_i\Big|P^{-1}\sum_j a_{ij}-s\Big|\to0.
\]
For example, split prompts into four equal groups. Use inner products $+0.10/P$ within each group and $-0.94/P$ across groups. Then $s=0.68$. At $q=1$ this statement concerns limiting fractions. A global mean alone is insufficient (\app{sec:regular}).

\section{Repeated Updates Do Not Certify Success}\label{sec:updates}

Can every prompt receive a growing number of updates while many are still lost? Let $d=d_P\to0$ as $P\to\infty$. Write $PZ_P$ and $PL_P$ for the numbers of never-updated and permanently lost prompts, respectively.

For $1/2<s<1$ and $h(z)=2\sigma(z)\sigma(-z)$, define
\begin{align*}
 I&=\int_0^\infty \frac{h(-sx)}{h((1-s)x)}\,dx,\\
 J_{\rm clk}&=\max_{0\le v<1}\left\{Iv-\sum_{m\ge1}\frac{v^m}{m^2}\right\}.
\end{align*}
Here $I$ controls the first update. $J_{\rm clk}$ is the cost of a sufficient test for loss over all updates. The gap $0<J_{\rm clk}<I-1$ leaves room for both effects.

\smallskip
\begin{theorem}[Repeated updates and permanent loss]\label{th:repeated}
Use the equal-angle model of \thm{th:fluid} with two responses and $1/2<s<1$. As $d\to0$ and $P\to\infty$, $L_P\to0$ in probability. If $d\log P\to0$, every prompt succeeds with probability tending to one.

\emph{Repeated updates.} If $d\log P\to\kappa\in(J_{\rm clk},I)$, there exist $T,\rho_0>0$ such that for every fixed $0<b<\kappa-J_{\rm clk}$, with probability tending to one,
\[
 \min_i u_i(\lceil TP/d\rceil)\ge\lceil\rho_0/d\rceil,\qquad
 PL_P\ge e^{b/d}.
\]

\emph{Full coverage.} Let $C_*$ be the variance correction in \eqref{eq:smallconstant}. If $\log P-I/d-C_*\to\log\mu$ for $0<\mu<\infty$, then $PZ_P\Rightarrow\operatorname{Poisson}(\mu)$. For every fixed $0<b<I-J_{\rm clk}$, with probability tending to one,
\[
 P(L_P-Z_P)\ge e^{b/d}.
\]
If $d\log P\to\kappa>I$, $PZ_P$ diverges in probability.
\end{theorem}

\para{A concrete example}
Take $s=0.9$ and $d=1/\log P$. Here $J_{\rm clk}<0.73<1<I$. With $T=5$ and $\rho_0=0.4$ (\app{ap:minimum}), every prompt has received at least $\lceil0.4\log P\rceil$ updates by $\lceil5P\log P\rceil$ active groups, yet at least $P^{0.27}$ prompts are permanently lost, with probability tending to one.

We measured the minimum count at this checkpoint and continued the \emph{same paths} to the stopping criterion in \app{sec:endings}. Both bounds held in $63/64$, $48/48$ and $16/16$ runs at $P=256,1024,4096$, respectively. At $P=4096$, every prompt in every run had at least six updates and each run lost at least 116 prompts. The theoretical lower bounds, rounded up, are four and ten.

\subsection{A Common Random Threshold}

Give each prompt an independent Poisson clock with unit-exponential waiting times $E_{i,j}$ \citep{davis,pemantle}. Running clock $i$ at rate $h(z_i)$ selects the next prompt in proportion to its activity, as in \secnum{sec:crowd}.

After $n$ events, every prompt awaiting its first update has logit $-sx_n$, where $x_n=nd/P$. The next event occurs after $R_n/(PH_n)$, with $H_n$ the mean activity and $R_n$ conditionally unit exponential. A clock that never rings accumulates scaled time
\[
 B_{P,d}=\sum_{n\ge0}\frac{dR_n}{P}\frac{h(-sx_n)}{H_n}.
\]
A prompt never updated has $dE_{i,0}\ge B_{P,d}$, and strict inequality suffices. For $\liminf d\log P>0$, the count variance gives $B_{P,d}=I+dC_*+o_{\PP}(d)$ (\app{sec:small}). With high probability, the counts of $E_{i,0}$ exceeding $I/d+C_*\pm\delta$ bracket $PZ_P$. Each count is binomial with mean $Pe^{-I/d-C_*\mp\delta}\to\mu e^{\mp\delta}$ in the critical window. Letting $\delta\downarrow0$ gives the Poisson limit.

For $\kappa\in(J_{\rm clk},I)$, the gap $I-\kappa$ lets us bound the time to the first $\lceil\rho_0/d\rceil$ rings simultaneously for all prompts (\app{ap:minimum}).

\para{Why a prompt can still be lost}
At count $j$, the rate is at most $e^{dAj}h(-sx_n)$ since $A=1+s/P$ and $|(\log h)'|\le1$. Each ring therefore consumes at least $de^{-dAj}E_{i,j}$ of the common budget. Hence
\begin{equation}\label{eq:shorttest}
 W_i=d\sum_{j\ge0}e^{-dAj}E_{i,j}>B_{P,d}
 \ \Longrightarrow\ i\text{ is lost}.
\end{equation}
On this event the clock rings only finitely often, so the logit tends to $-\infty$ by \eqref{eq:logit}.

Delays can accumulate over many rings. For $0<v<1$, independence gives
\begin{align*}
 d\log\EE e^{vW_i/d}
 &=-d\sum_{j\ge0}\log(1-ve^{-dAj})\\
 &\longrightarrow \sum_{m\ge1}\frac{v^m}{m^2}.
\end{align*}
Exponential tilting yields the cost $J_{\rm clk}$. Comparing the independent $W_i$ with a high-probability upper bound on $B_{P,d}$ gives the loss count (\app{ap:lossbound}).

\begin{table}[b]
\captionsetup{width=.84\linewidth}
\setlength{\tabcolsep}{9pt}
\renewcommand{\arraystretch}{1.1}
\caption{\textbf{Full coverage still leaves losses.} The final column gives the smallest number lost among runs where every prompt was updated. All 3,712 paths met the stopping criterion in \app{sec:endings}. Full results appear in \app{sec:emp-pop}.}
\label{tab:joint}
\centering
\begin{tabular}{@{}rrrrr@{}}
\toprule
$P$ & $\mu$ & $e^{-\mu}$ & All updated & Min.\ lost\\
\midrule
2,048 & 0.5 & 0.6065 & 655/1,024 & 148\\
2,048 & 1 & 0.3679 & 409/1,024 & 165\\
2,048 & 2 & 0.1353 & 155/1,024 & 188\\
8,192 & 1 & 0.3679 & 260/640 & 620\\
\bottomrule
\end{tabular}
\end{table}

\subsection{Full Coverage and Permanent Loss}
At $s=0.9$ we computed $I=2.2451114$ and $C_*=0.6465698$. Setting $d=I/(\log(P/\mu)-C_*)$ gives the limiting probability $e^{-\mu}$ of updating every prompt. Of the 1,479 runs with full coverage in Table~\ref{tab:joint}, none solved every prompt. All four observed coverage frequencies exceed $e^{-\mu}$. The largest absolute discrepancy over the frequencies for zero, one and two missing prompts was $0.03838$, rounded up.

\section{A Sharp Margin Guarantees Survival}\label{sec:safe}

The equal-angle model has margin $\sqrt{(1-s+s/P)/P}$, which vanishes as $P$ grows. We now return to the finite autoregressive model of \secnum{sec:model}. Its worst-case guarantee depends on answer length and on which success counts trigger an update through $r=k/(N\ell)$.

\begin{figure}[tbp]
\centering
\paperfigure{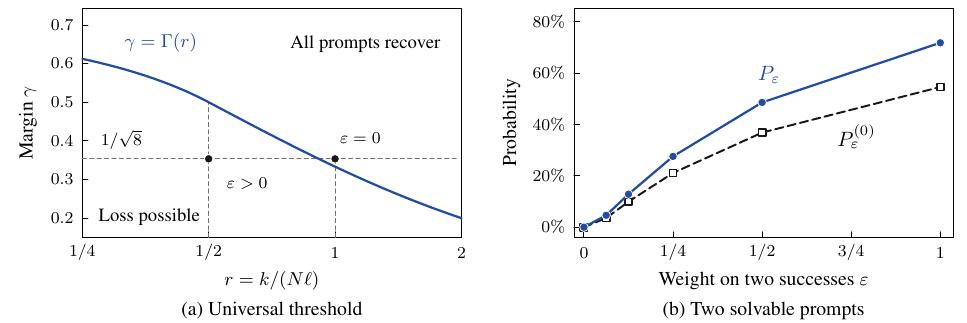}{.955\linewidth}
 \caption{In the opening example, $\gamma=1/\sqrt{8}$. Groups with one or two successes have weights $1$ and $\varepsilon$, respectively. (a) Setting $\varepsilon$ to zero moves the pair from $r=1/2$ to $r=1$, across the threshold in \thm{th:sharp}. (b) From zero initialization, $P_\varepsilon$ is the probability of losing either prompt and $P_\varepsilon^{(0)}$ the probability that only one is ever active. Lines connect computed values. The exact mean iteration solves both prompts for every weight shown. See \app{sec:epsilon} and Table~\ref{tab:rare}.}
 \label{fig:front}
\end{figure}

\smallskip
\begin{theorem}[Sharp universal margin]\label{th:sharp}
Let
\[
 \Gamma(r)=
 \begin{cases}
 (1+2r)^{-1} & r\ge\tfrac12,\\
 \sqrt{(1-r)/2} &0<r<\tfrac12 .
 \end{cases}
\]
For every instance satisfying \eqref{eq:margin} with $\gamma\ge\Gamma(r)$, every finite $w_0$ and every fixed $\eta>0$, \eqref{eq:group} gives, almost surely,
\begin{equation}\label{eq:direction}
 p_i(w_t)\longrightarrow1\quad\text{for every }i,\qquad
 \frac{w_t}{\log t}\longrightarrow \frac{\rho}{k\norm\rho^2},
\end{equation}
where $\rho=\arg\min_{x\in\conv\mathcal X}\norm{x}$. The same assertion holds for the deterministic iteration with each increment replaced by its conditional mean.

For every choice of $N,M,c_j$ and $0<\gamma<\Gamma(r)$, there are at most three prompts with exactly this margin, each of length $N$, for which, from every finite initial vector and for every fixed $\eta>0$, both of the following have strictly positive probability under \eqref{eq:group}.
\begin{enumerate}
\item Every prompt succeeds in the limit.
\item A specified prompt has success probability tending to zero, receives only finitely many active groups, and all others succeed in the limit.
\end{enumerate}
On the same examples the exact mean update has open sets of initial vectors with each outcome, for each fixed step size.
\end{theorem}

Figure~\ref{fig:front} shows the threshold. The guarantee gives no uniform bound on the waiting time. A margin below $\Gamma$ by itself does not predict failure. Both branches meet at $r=1/2$. When all mixed groups are active, the thresholds for $N=1,2,3$ are $1/3,1/2,1/\sqrt3$ respectively. The limiting direction $\rho/\norm\rho^2$ before the factor $1/k$ is the minimum norm vector with unit margin. Indeed, $\ip{x_e}{\rho}\ge\norm\rho^2$ by projection, and a vector feasible for those margins has inner product at least one with $\rho$. The same facts imply $\norm\rho=\gamma$.

\newpage
\subsection{Why the Threshold Has Two Branches}
A missed prompt can produce almost no gradient when a correct response is very unlikely. The question is whether its chance of a correction can keep shrinking as the shared parameter grows.

Write $\Ect\Delta w_t=\sum_e a_{te}x_e$ with $a_{te}>0$. Set $a_t=\sum_e a_{te}$, $A_t=1+\sum_{j<t}a_j$ and $y_t=w_t/A_t$. By Lemmas~\ref{lem:drift} and~\ref{lem:clock}, $A_t\to\infty$. Every limit point $y$ lies in the part of the unit ball satisfying $\ip u y\ge\gamma$. This leaves at most $\sqrt{1-\gamma^2}$ of the norm perpendicular to $u$.

For $m_{ij}(y)=\min_a\ip{x_{ija}}{y}$, put $m_i=\min_j m_{ij}$ and $D_i=\sum_j(-m_{ij})_+$. The minimum activation exponent is
\[
 g(y)=\min_i\{\ell D_i(y)+k(m_i(y))_+\}.
\]
The drift argument in \app{ap:obstruct} compares this exponent with radial growth through $\Psi(y)=\norm y^2-g(y)/k$. When some margin is nonpositive, let $b$ be a most negative feature difference. Its prompt gives $g(y)\le -N\ell\ip b y$. Thus
\[
 r\Psi(y)\ge r\norm y^2+\ip b y .
\]

\para{When the norm constraint binds}
Let $v$ be the norm of the component of $y$ perpendicular to $u$ and write $R_\gamma=\sqrt{1-\gamma^2}$. Since $\ip u b\ge\gamma$ and $\norm b\le1$, the last expression is bounded below by
\[
 (r+1)\gamma^2+rv^2-R_\gamma v,\qquad 0\le v\le R_\gamma.
\]
For $r\ge1/2$ the minimum occurs at $v=R_\gamma/(2r)$. For $r<1/2$ it occurs on the sphere at $v=R_\gamma$. Setting these minima to zero gives the two branches of $\Gamma(r)$. The constructions in \app{ap:construct} attain the geometric bound.

On late rounds of a failure path with all margins positive, Lemma~\ref{lem:records} gives $\Psi(y_t)\ge\gamma^2-o(1)$. The drift of $\norm{y_t}^2$ gives $\sum_t a_t(\Psi(y_t))_+/A_t<\infty$. Since $\sum_t a_t/A_t=\infty$, a strictly positive lower bound rules out failure.

\para{Equality} Success is still almost sure when the margin equals the threshold. The preceding argument permits a limiting direction where the rarest necessary corrections and the most common remaining updates have the same exponential order. Dropping the failed prompts from the drift here would assume the desired conclusion. A second issue is that a sampled response can visit an incorrect prefix and produce a step against the separator. We handle both issues by looking at motion perpendicular to a candidate direction. Lemma~\ref{lem:only} reduces failure to finitely many candidate directions. The uniform escape probability of Lemma~\ref{lem:escape} excludes convergence to each of them (\app{sec:boundary}).

\subsection{Which Prompts Survive Together?}
For a nonempty set $G$ of prompts let $\rho_G$ minimize norm over the convex hull of all target differences in $G$. Put $R_G=\norm{\rho_G}$. The minimum-norm vector with unit margin on $G$ is $v_G=\rho_G/R_G^2$.

If $\ell D_i(v_G)>k$ for every $i\notin G$, then from every finite start, with positive probability, exactly the prompts in $G$ succeed and $w_t/\log t\to v_G/k$. Every omitted prompt receives only finitely many active groups (\thm{th:subset}).

Thus complete success is always a possible outcome for a separable instance. Strictly below the worst-case guarantee, the issue is whether it is the only outcome up to a null set. The condition needs a convex optimization on the retained prompts and an evaluation of the deficits on the rest. The matching examples in \app{ap:construct} prove sharpness in \thm{th:sharp}.

\para{The opening pair} Let two unit vectors $x_1,x_2$ have $\ip{x_1}{x_2}=-c$, $0<c<1$. Take uniformly sampled prompts, each requiring $N$ independent ones with common logit $\ip{x_i}w$ and no intercept. The normalized margin is $\sqrt{(1-c)/2}$. By Corollary~\ref{cor:pair}, one prompt is permanently lost with positive probability exactly when $N\ell c>k$. For $N=2$, $M=3$ and $c=3/4$ the normalized margin is $1/\sqrt8$. Requiring exactly one success lowers the universal sufficient threshold from $1/2$ to $1/3$. With weights $(1,\varepsilon)$, the probability of loss falls from $0.7179271951$ to $2.0997860\times10^{-4}$ as the second weight falls from $1$ to $1/128$.

Increasing any finite group size while using all mixed groups preserves the worst-case margin threshold. Increasing the minimum number of \emph{failures} required for an update can lower it. At the threshold, with standardized weights and a fixed step size, a larger group shortens the typical parameter jump. This can turn an infinite mean recovery time into a finite one (\app{sec:tail}). A finite-time experiment can therefore favor larger groups even when the worst-case guarantee is unchanged.

\section{Numerical Checks}\label{sec:evidence}
\subsection{Permanent Losses in Finite Populations}

Averaged over 128 systems of $4096$ prompts, the observed loss fraction is within $0.000760$ of the prediction in all seven configurations (Table~\ref{tab:population}). Each prompt has one token. No parameters were fitted. All 896 trajectories reached a state with a conditional upper bound below $6.1\times10^{-11}$ on \emph{any} future change invalidating their classification, assuming ideal arithmetic and sampling. This bound controls the stopping decision only.

We also sampled every prompt and answer for 96 fresh systems in each of eight configurations (\app{sec:emp-pop}) at budgets of $4,16,64,256$ raw groups per prompt. The largest errors in mean zero-event rate, $\pass{1}$ and $\pass{256}$ were $0.001321$, $0.000647$ and $0.000667$. At the last budget every prompt had been sampled in every run. In the first row of Table~\ref{tab:population}, $\pass{1}$ rose from $0.5$ to $0.85636$, while $\pass{256}$ fell from $1-2^{-256}$ to $0.87694$. Figure~\ref{fig:population} shows their evolution.

\para{The same early training can end in opposite outcomes} Two rules with opposite outcomes can be almost indistinguishable at the start. Take $M=3$, $s=2/3$ and equal positive jump sizes. Either accept only a single success or only a single failure. The first policy solves every prompt almost surely, while the second loses a positive fraction. Both have initial activity probability $3/8$ and identical first-step distributions. More strongly, the laws of the prompt indices and parameter sequence through any $T=o(\sqrt P)$ raw rounds have total variation distance tending to zero. See \app{ap:early} for the coupling. At 256 raw groups per prompt, $\pass{256}$ was $0.86450$ using a single failure and $0.99999$ using a single success. All measurements use exact probabilities on the training prompts.

\para{Unequal interactions} We kept the predictions for $s=0.68$ and changed to the four-block structure of Corollary~\ref{cor:regular}. One quarter of the interactions are now helpful up to the diagonal correction. With $d=1$ the predicted loss was $0.032160$ and the measured fraction was $0.032288$ (SE $0.000201$). With $d=2$ the corresponding pair was $0.089414$ and $0.089483$ (SE $0.000263$). There were 96 fresh runs at each setting.

\subsection{A Matched Start on Frozen Image Features}

We trained a 64-unit ReLU encoder and ten-way classifier on 3,823 images from the UCI optical digit data \citep{digits}. Test digit accuracy was $95.60\%$. We froze the encoder and formed 449 disjoint four-image sets from the test split. Each set defines two prompts with two images each. A response must give both parity bits correctly. An incorrect first bit changes the gradient of the second. We trained a fresh shared 64-dimensional readout from zero on the two prompts in each set and evaluated those same prompts.

Compare $M=3$, $\eta=1$ and weights $(1,1)$ or $(4/3,0)$. At $p=1/4$ both have exactly the same $W(p)$ and hence the same initial expected update on each prompt. Before simulating, we computed $D_b(v_{\{g\}})$ for target $b$ and the other prompt $g$ (\eqref{eq:diagnosis}). The 131 targets scoring at least $1.15$ among 898 form the fixed high-risk set. For each rule and four-image set, we generated 4,096 paths.

At 256 groups the one-success rule had lower single-attempt accuracy, $0.91046$ versus $0.92360$. It had higher $\pass{256}$, $0.98812$ versus $0.94851$. The single-attempt ranking reversed by 4,096 groups (Table~\ref{tab:short}). The threshold result is compatible with a cost to learning speed. The two rules also differ in conditional update variance. Matching the initial mean alone cannot isolate all finite-time effects.

\begin{table}[ht]
\captionsetup{width=.84\linewidth}
\setlength{\tabcolsep}{9pt}
\renewcommand{\arraystretch}{1.1}
\caption{\textbf{Two update rules with the same initial mean.} At 4,096 groups, the no-event frequency counts paths with no target update and at least one update on the other prompt, on the same 131 high-risk targets. Both accuracy columns use all 898 targets (\app{sec:digits}).}
\label{tab:short}
\centering
\begin{tabular}{@{}lrrr@{}}
\toprule
Weights & No event & $\pass{1}$ & $\pass{256}$\\
\midrule
$(1,1)$ & 0.21842 & 0.95046 & 0.95145\\
$(4/3,0)$ & 0.02645 & 0.97968 & 0.99532\\
\bottomrule
\end{tabular}
\end{table}

At 4,096 groups, the frequency of no target event on the high-risk set fell from $0.21842$ to $0.02645$. On 122 targets with at least ten such paths at $2^{80}$ groups under $(1,1)$, the correlation between predicted and observed activity exponents was $0.99880$ (\app{sec:digits}). The selection threshold excludes nine targets.

\clearpage
\section{Scope and Conclusion}

A solvable prompt can be lost even when every pairwise conflict vanishes with population size and every prompt receives repeated updates. Our results suggest three ways to assess this risk in the models studied here.

\para{Track recovery by prompt}
At fixed checkpoints, report each prompt's success rate and cumulative number of active groups. Two rules can produce nearly indistinguishable early parameter trajectories and have different long-run outcomes. Even the minimum update count can grow while many prompts are lost.

\para{Distinguish small weights from zero weights}
Changing $\ell$ or $k$ requires changing which groups trigger updates. In Figure~\ref{fig:front}, reducing $\varepsilon$ from $1$ to $1/128$ cuts the loss probability from $71.79\%$ to about $0.021\%$ while $k=1$. Setting $\varepsilon=0$ raises $k$ to $2$ and rules out loss.

\para{Measure waiting time as well as eventual success}
Report the fraction of prompts still awaiting recovery at several training budgets. When all mixed groups are active, increasing $M$ leaves the worst-case margin unchanged. Yet in the critical two-prompt example with standardized weights, $N=2$ and $\eta=1.2$, raising $M$ from $2$ to $16$ changes the mean recovery time from infinite to finite (\app{sec:tail}).

These results assume a fixed representation and the update in \eqref{eq:group}. They do not quantify the effect of training the representation or using an optimizer with memory. The guarantee also needs a unique correct sequence. With several correct answers, even a reference solution of maximal margin on every prompt can give a misleading certificate (\app{sec:limits}).

\pdfbookmark[1]{Impact Statement}{navstatements6}
\section*{Impact Statement}
This paper develops mathematical foundations for understanding capability retention in learning from binary rewards. Its results may help identify training procedures that improve average accuracy while degrading performance on a subset of tasks, and motivate more informative evaluation of such effects. The analyses concern specified policy and update models. Their relevance to deployed systems depends on those systems' representation, verifier, and optimization dynamics. No new personal data are collected in this work.

\clearpage
\pdfbookmark[1]{References}{refs}
\bibliographystyle{plainnat}
\bibliography{references}

\begin{thebibliography}{20}
\providecommand{\natexlab}[1]{#1}
\providecommand{\url}[1]{\texttt{#1}}
\expandafter\ifx\csname urlstyle\endcsname\relax
  \providecommand{\doi}[1]{doi: #1}\else
  \providecommand{\doi}{doi: \begingroup \urlstyle{rm}\Url}\fi

\bibitem[Alpaydin and Kaynak(1998)]{digits}
Ethem Alpaydin and Cenk Kaynak.
\newblock Optical recognition of handwritten digits.
\newblock UCI Machine Learning Repository, 1998.
\newblock CC BY 4.0.
  \href{https://doi.org/10.24432/C50P49}{doi:10.24432/C50P49}.

\bibitem[Barakat et~al.(2026)Barakat, Chakraborty, Pahwa, and Bedi]{barakat}
Anas Barakat, Souradip Chakraborty, Khushbu Pahwa, and Amrit~Singh Bedi.
\newblock {Prompt Interference in LLM Post-Training: Why Pass@k Optimization
  Can Degrade Pass@1}.
\newblock \emph{arXiv preprint arXiv:2602.21189}, 2026.

\bibitem[Bena{\"i}m and {Le Boudec}(2011)]{benaim}
Michel Bena{\"i}m and Jean-Yves {Le Boudec}.
\newblock {On Mean Field Convergence and Stationary Regime}.
\newblock \emph{arXiv preprint arXiv:1111.5710}, 2011.

\bibitem[Chakma et~al.(2026)Chakma, Sakib, Haque, and Arman]{chakma}
Chandak Chakma, Syed~Nazmus Sakib, Nafiul Haque, and Shifat~E. Arman.
\newblock {Unlearnable, or Unmeasured? On the Reliability of Difficulty Labels
  in RLVR}.
\newblock \emph{arXiv preprint arXiv:2609.40115}, 2026.

\bibitem[Chen et~al.(2026)Chen, He, and Zhao]{chen}
Yulin Chen, He~He, and Chen Zhao.
\newblock {The Unlearnability Phenomenon in RLVR for Language Models}.
\newblock \emph{arXiv preprint arXiv:2605.16787}, 2026.

\bibitem[Davis(1990)]{davis}
Burgess Davis.
\newblock Reinforced random walk.
\newblock \emph{Probability Theory and Related Fields}, 84:\penalty0 203--229,
  1990.

\bibitem[Huang et~al.(2026)Huang, Wen, Chi, Wei, Singh, Liang, and Chen]{huang}
Yu~Huang, Zixin Wen, Yuejie Chi, Yuting Wei, Aarti Singh, Yingbin Liang, and
  Yuxin Chen.
\newblock {On the Emergence of Implicit Curriculum in RLVR Learning Dynamics}.
\newblock In \emph{Proceedings of the 43rd International Conference on Machine
  Learning}, volume 306 of \emph{Proceedings of Machine Learning Research},
  pages 47891--47938. PMLR, 2026.

\bibitem[Kurtz(1970)]{kurtz}
Thomas~G. Kurtz.
\newblock Solutions of ordinary differential equations as limits of pure jump
  {M}arkov processes.
\newblock \emph{Journal of Applied Probability}, 7\penalty0 (1):\penalty0
  49--58, 1970.

\bibitem[Li et~al.(2021)Li, Wei, Chi, and Chen]{li}
Gen Li, Yuting Wei, Yuejie Chi, and Yuxin Chen.
\newblock {Softmax Policy Gradient Methods Can Take Exponential Time to
  Converge}.
\newblock \emph{arXiv preprint arXiv:2102.11270}, 2021.

\bibitem[Lin et~al.(2025)Lin, Mei, Aghaei, Lu, Dai, Agarwal, Schuurmans,
  Szepesvari, and Vaswani]{lin}
Max~Qiushi Lin, Jincheng Mei, Matin Aghaei, Michael Lu, Bo~Dai, Alekh Agarwal,
  Dale Schuurmans, Csaba Szepesvari, and Sharan Vaswani.
\newblock {Rethinking the Global Convergence of Softmax Policy Gradient with
  Linear Function Approximation: The Case of Multi-Armed Bandits}.
\newblock \emph{arXiv preprint arXiv:2505.03155}, 2025.

\bibitem[Mei et~al.(2025)Mei, Dai, Agarwal, Ghavamzadeh, Szepesvari, and
  Schuurmans]{mei}
Jincheng Mei, Bo~Dai, Alekh Agarwal, Mohammad Ghavamzadeh, Csaba Szepesvari,
  and Dale Schuurmans.
\newblock {Ordering-based Conditions for Global Convergence of Policy Gradient
  Methods}.
\newblock \emph{arXiv preprint arXiv:2504.02130}, 2025.

\bibitem[Mousavi-Hosseini and Erdogdu(2026)]{bar}
Alireza Mousavi-Hosseini and Murat~A. Erdogdu.
\newblock {Post-Training with Policy Gradients: Optimality and the Base Model
  Barrier}.
\newblock In \emph{Proceedings of the 43rd International Conference on Machine
  Learning}, volume 306 of \emph{Proceedings of Machine Learning Research},
  pages 90680--90713. PMLR, 2026.

\bibitem[Nguyen et~al.(2025)Nguyen, La, Nguyen, Chawla, Nguyen, and
  Doan]{nguyen}
Phuc~Minh Nguyen, Chinh~D. La, Duy M.~H. Nguyen, Nitesh~V. Chawla, Binh~T.
  Nguyen, and Khoa~D. Doan.
\newblock {The Reasoning Boundary Paradox: How Reinforcement Learning
  Constrains Language Models}.
\newblock \emph{arXiv preprint arXiv:2510.02230}, 2025.

\bibitem[Pemantle(2007)]{pemantle}
Robin Pemantle.
\newblock A survey of random processes with reinforcement.
\newblock \emph{Probability Surveys}, 4:\penalty0 1--79, 2007.

\bibitem[Shao et~al.(2024)Shao, Wang, Zhu, Xu, Song, Bi, Zhang, Zhang, Li, Wu,
  and Guo]{shao}
Zhihong Shao, Peiyi Wang, Qihao Zhu, Runxin Xu, Junxiao Song, Xiao Bi, Haowei
  Zhang, Mingchuan Zhang, Y.K. Li, Y.~Wu, and Daya Guo.
\newblock {DeepSeekMath: Pushing the Limits of Mathematical Reasoning in Open
  Language Models}.
\newblock \emph{arXiv preprint arXiv:2402.03300}, 2024.

\bibitem[Soudry et~al.(2018)Soudry, Hoffer, Nacson, Gunasekar, and
  Srebro]{soudry}
Daniel Soudry, Elad Hoffer, Mor~Shpigel Nacson, Suriya Gunasekar, and Nathan
  Srebro.
\newblock The implicit bias of gradient descent on separable data.
\newblock \emph{Journal of Machine Learning Research}, 19\penalty0
  (70):\penalty0 1--57, 2018.

\bibitem[Suk and Duan(2025)]{gap}
Joe Suk and Yaqi Duan.
\newblock {On the optimization dynamics of RLVR: Gradient gap and step size
  thresholds}.
\newblock \emph{arXiv preprint arXiv:2510.08539}, 2025.

\bibitem[Thrampoulidis et~al.(2025)Thrampoulidis, Mahdavi, and Deng]{adv}
Christos Thrampoulidis, Sadegh Mahdavi, and Wenlong Deng.
\newblock {Advantage Shaping as Surrogate Reward Maximization: Unifying Pass@K
  Policy Gradients}.
\newblock \emph{arXiv preprint arXiv:2510.23049}, 2025.

\bibitem[Walder and Karkhanis(2025)]{pk}
Christian Walder and Deep Karkhanis.
\newblock {Pass@K Policy Optimization: Solving Harder Reinforcement Learning
  Problems}.
\newblock \emph{arXiv preprint arXiv:2505.15201}, 2025.

\bibitem[Yue et~al.(2025)Yue, Chen, Lu, Zhao, Wang, Yue, Song, and Huang]{yue}
Yang Yue, Zhiqi Chen, Rui Lu, Andrew Zhao, Zhaokai Wang, Yang Yue, Shiji Song,
  and Gao Huang.
\newblock {Does Reinforcement Learning Really Incentivize Reasoning Capacity in
  LLMs Beyond the Base Model?}
\newblock \emph{arXiv preprint arXiv:2504.13837}, 2025.

\end{thebibliography}

\clearpage
\appendix
\numberwithin{theorem}{section}
\numberwithin{equation}{section}
\allowdisplaybreaks[2]
\pdfbookmark[1]{Guide to the Proofs}{navappguide1}
\section*{Guide to the Proofs}
\begin{center}
\begin{tabular}{@{}lll@{}}
\toprule
Main result & Argument & Start page\\
\midrule
\thm{th:fluid} & \app{sec:many}. Surviving sets and count dynamics & \pageref{sec:many}\\
 & \app{ap:terminal}. From finite time to permanent loss & \pageref{ap:terminal}\\
 & \app{sec:regular}. Balanced interactions of either sign & \pageref{sec:regular}\\
\thm{th:repeated} & \app{sec:small}. Coverage and the common random threshold & \pageref{sec:small}\\
 & \app{ap:minimum}. Simultaneous lower bound on update counts & \pageref{ap:minimum}\\
\thm{th:sharp} & \app{sec:geometry}. Drift, geometric obstruction and equality & \pageref{sec:geometry}\\
 & \app{sec:subsets} and \ref{ap:construct}. Certificate and matching examples & \pageref{sec:subsets}\\
\midrule
Further results & \app{sec:pair}. Two prompts, transfer and ties & \pageref{sec:pair}\\
 & \app{ap:tests}. Numerical protocols and stopping bounds & \pageref{ap:tests}\\
 & \app{sec:tail}. Recovery times & \pageref{sec:tail}\\
 & \app{sec:limits}. Multiple correct answers & \pageref{sec:limits}\\
\bottomrule
\end{tabular}
\end{center}

\section{The universal margin guarantee}\label{sec:geometry}
The upper bound in \thm{th:sharp} includes equality. The matching constructions are in \app{ap:construct}.

\subsection{Conditional drift and exponential rates}

For the geometry, omit fixed intercepts from the following homogeneous functions. They change only comparison constants. Define
\begin{align*}
 z_e(w)&=\ip{x_e}w,&
 m_{ij}&=\min_a z_{ija},&
 m_i&=\min_j m_{ij},\\
 d_{ij}&=(-m_{ij})_+,&
 D_i&=\sum_j d_{ij},&
 S_i&=\ell D_i+k(m_i)_+,\\
 Q_{ija}&=\ell D_i+(k-1)(m_i)_++z_{ija}+d_{ij},&&&
 g&=\min_e Q_e=\min_i S_i .
\end{align*}
Here $a$ ranges only over alternatives. The last identity follows by taking the least $z_{ija}+d_{ij}$ in a prompt. Two inequalities used repeatedly are
\begin{equation}\label{eq:compare}
 z_e\le \frac{g}{k}+(Q_e-g), \qquad
 z_e\le (m_i)_++(Q_e-S_i).
\end{equation}
For the first inequality use the second and $k(m_i)_+\le S_i$, $k\ge1$.

\begin{lemma}[Conditional drift]\label{lem:drift}
With $\Ect$ conditional on the history before the round, write
\begin{equation}\label{eq:coeff}
 \Ect\Delta w_t=\sum_e a_{te}x_e,\quad a_{te}\asymp e^{-Q_e(w_t)},\quad
 a_t=\sum_e a_{te}\asymp e^{-g(w_t)}.
\end{equation}
The increments are uniformly bounded, and $\Ect\norm{\Delta w_t}\le C a_t$. The constants have no dependence on the state.
\end{lemma}
\begin{proof}
If $\pi_{ija}$ is the conditional probability of alternative $a$ at the correct prefix, softmax gives
\[
 \pi_{ija}\asymp e^{-z_{ija}-d_{ij}},\quad
 p_i\asymp e^{-D_i},\quad 1-p_i\asymp e^{-(m_i)_+},
 \quad \nabla\log p_i=\sum_{j,a}\pi_{ija}x_{ija}.
\]
The failure probability is between the largest conditional token error probability and the sum of all such probabilities. This also gives
$1-p_i\le\sum_{j,a}\pi_{ija}\le N(1-p_i)$.
Substitute in \eqref{eq:mean} with $a_{te}=\eta\nu_i W(p_i)\pi_{ija}/(1-p_i)$. The total mass is comparable to the probability of an active round. All scores are bounded on the finite tree, including after errors. Inactive rounds have zero increment. This proves the absolute moment bound. The deterministic case follows by conditional expectation.
\end{proof}

A margin above the threshold leaves a failure path no direction in which to grow. The argument cannot follow a standard classification proof because of the negative tail. A very negative target margin suppresses the chance of sampling a correct answer. A misclassified token can therefore receive a vanishing correction even while the projected gradient tends to zero. We compare growth of the parameter norm with cumulative conditional update mass.

\subsection{Sampling noise is of lower order than the drift}
Set $A_t=1+\sum_{j<t}a_j$, $\zeta_t=\Delta w_t-\Ect\Delta w_t$ and $y_t=w_t/A_t$. Constants $C,c>0$ in bounds may change from line to line. All almost-sure arguments below hold on common probability-one events.
\begin{lemma}\label{lem:clock}
We have $A_t\to\infty$ almost surely,
\[
 \sum_{j<t}\zeta_j=O(A_t^{2/3}),\quad
 \norm{w_t}\le A_t+O(A_t^{2/3}),\quad
 \ip u{w_t}\ge\gamma A_t-O(A_t^{2/3}).
\]
Also $\sum_{j<t}\norm{\Delta w_j}=O(A_t)$,
$\sum_{j<t}\ip{w_j}{\zeta_j}=O(A_t^{5/3})$ and
$\sum_j\ip{y_j}{\zeta_j}/A_j$ converges.
\end{lemma}
\begin{proof}
For any $p>1$, $\sum_t a_t/A_t^p$ is bounded by a deterministic constant by comparison with an integral, as $a_t$ is bounded. The conditional second moments of $\zeta_t$ and the centered norm increments are at most $C a_t$. Dividing their martingale differences by $A_t^{2/3}$ gives convergent series by the square-integrable martingale convergence theorem. If $A_t$ were bounded, summation by parts would give convergence of the unscaled series as well. The conditional drifts would be absolutely summable. Then $w_t$ would converge to a finite vector, contradicting \eqref{eq:coeff}, which bounds $a_t$ away from zero on compact sets. Kronecker's lemma now gives the stated first bound and the analogous one for centered norms. Summing the drift, with \eqref{eq:margin}, proves the norm and projection bounds. Finally $\norm{y_t}$ is almost surely bounded. Localize at $\norm y\le L$ and take the countable union over integer $L$. For $\ip{w_t}{\zeta_t}/A_t^{5/3}$ and $\ip{y_t}{\zeta_t}/A_t$ the two variance sums are bounded by multiples of $\sum a_t/A_t^{4/3}$ and $\sum a_t/A_t^2$, respectively. Apply the same argument.
\end{proof}

Write $m(w)=\min_e z_e(w)$. Finiteness of the atom set and \eqref{eq:coeff} imply
\begin{equation}\label{eq:softmin}
 \sum_e a_{te}(Q_e-g)\le C a_t .
\end{equation}
Indeed $x e^{-x}$ is bounded on the positive half-line. With the minimum taken inside a prompt the same argument holds for that prompt's mass. These bounds concern the conditional mean only. An individual update need not lie in the cone generated by $\mathcal X$.

\begin{lemma}[A return from a large positive margin is impossible]\label{lem:records}
Either $m(w_t)>0$ eventually and \eqref{eq:direction} holds, or $(m(w_t))_+=o(A_t)$.
\end{lemma}
\begin{proof}
When $m(w)>0$ we have $g=k m$. Suppose nonpositive margins occur infinitely often and $m(w_t)/A_t$ has positive limsup. Choose $0<\delta<\gamma^2$ below that limsup. For arbitrarily late $l$ with $m(w_l)\ge\delta A_l$, let $t$ be the first subsequent nonpositive time and let $v$ be the last index in $[l,t)$ with $m(w_v)\ge\delta A_v$. For every $v<j<t$ we have $m(w_j)<\delta A_j$. On $[v,t)$ we have
\[
 \ip{w_j-w_v}{\EE_j\Delta w_j}\le a_j(m(w_j)-m(w_v)+C)
\]
by \eqref{eq:compare} and \eqref{eq:softmin}. Expanding the squared distance to $w_v$ gives
\[
 \norm{w_t-w_v}^2\le \delta(A_t-A_v)^2+O(A_t^{5/3}).
\]
The quadratic increments sum to $O(A_t)$ by bounded jumps. For the noise use the differences of prefix sums in Lemma~\ref{lem:clock}, including $\ip{w_v}{\sum_{j=v}^{t-1}\zeta_j}$. This works for intervals chosen retrospectively. For the drift use $m(w_j)-m(w_v)\le\delta(A_j-A_v)$ and the left Riemann sum of a linear function. The corresponding separator lower bound on the square is $\gamma^2(A_t-A_v)^2-O(A_t^{5/3})$. Thus $A_t-A_v=o(A_t)$, a contradiction to dropping from $m(w_v)\ge\delta A_v$. Indeed, $m$ is 1-Lipschitz and the displacement is $o(A_t)$.

If all margins are eventually positive, put $e_t=w_t-A_t\rho$. We have $m(w_t)\le\ip{w_t}{\rho}$ and $\ip{\rho}{x_e-\rho}\ge0$. Consequently $\ip{e_t}{\Ect\Delta w_t-a_t\rho}\le C a_t$. Expanding the square again gives $\norm{e_t}^2=o(A_t^2)$ using Lemma~\ref{lem:clock}, with the additional predictable term $A_t\rho$ handled by the identical variance estimate. Thus $y_t\to\rho$. Positive homogeneity and \eqref{eq:coeff} give
\[
 A_{t+1}-A_t=\exp\big[-(k\norm\rho^2+o(1))A_t\big].
\]
If a positive increasing clock has increments $\exp[-(c+o(1))A_t]$ with $c>0$, its ratio to $\log t$ tends to $1/c$. Apply the mean value theorem to $\exp((c\pm\epsilon)A_t)$, obtaining an eventual lower bound on the increments for the plus sign and an upper bound for the minus sign, then send $\epsilon$ to zero. This proves \eqref{eq:direction}.
\end{proof}

\subsection{A sharp geometric obstruction}\label{ap:obstruct}
On a putative failure path define
\[
 \Psi(y)=\norm y^2-g(y)/k.
\]
When some margin is nonpositive, take a most negative atom $b$. The prompt containing $b$ gives
$g(y)\le -N\ell\ip b y$, hence $\Psi(y)\ge\norm y^2+\ip b y/r$.
If all margins are positive on late rounds of the failure path, Lemma~\ref{lem:records} gives $\Psi(y_t)\ge\gamma^2-o(1)$ on those rounds.

For $a=\max(r,1/2)$ and $\mu=(2a+1)\gamma$, the following identity isolates the geometry.
\begin{align}
 r\norm y^2+\ip b y
 &=a\left\|y-\frac{\mu u-b}{2a}\right\|^2
   +\mu(\ip u y-\gamma)+(a-r)(1-\norm y^2) \notag\\
 &\quad +\mu\gamma-\frac{\norm{\mu u-b}^2}{4a}-(a-r).
 \label{eq:square}
\end{align}
The last line is bounded below by
\begin{equation}\label{eq:slack}
 \Delta_\gamma=\frac{(2a+1)^2\gamma^2-1}{4a}-(a-r).
\end{equation}
It is nonnegative precisely at and above $\Gamma(r)$. The norm constraint $\norm y\le1$ in the limit is essential for the second branch of the threshold.

\begin{lemma}[The only possible failure at equality]\label{lem:only}
Failure above the threshold has probability zero. At equality, on any remaining failure path, $y_t$ converges to
\[
 \rho_b=(\mu u-b)/(2a)
\]
for some atom $b$ satisfying $\norm b=1$ and $\ip u b=\gamma$. Put $R^2=\norm{\rho_b}^2$. Every atom attaining the most negative limiting margin equals $b$, and
$\ip b{\rho_b}=-rR^2$. Each prompt either has all margins at least $R^2$ at $\rho_b$, or has exactly $N$ positions with $b$ a worst alternative at every one of them.
\end{lemma}
\begin{proof}
Expanding $\norm{y_{t+1}}^2$ about $y_t$, using \eqref{eq:compare} and \eqref{eq:softmin}, gives
\begin{equation}\label{eq:lyap}
 \norm{y_{t+1}}^2-\norm{y_t}^2
 \le -2(a_t/A_t)\Psi(y_t)
     +2\ip{y_t}{\zeta_t}/A_t+\epsilon_t,\qquad
 \sum_t|\epsilon_t|<\infty .
\end{equation}
The expansion errors are bounded by a pathwise constant times
$(a_t+\norm{\Delta w_t}^2)/A_t^2$ using bounded jumps and bounded $y_t$. Summability follows by conditional expectations. By \eqref{eq:square} and Lemma~\ref{lem:clock}, the negative part of $\Psi(y_t)$ on the failure path is eventually at most $O(A_t^{-1/3})$ when $\Delta_\gamma\ge0$. Thus $\sum_t a_t(\Psi(y_t))_+/A_t<\infty$. Since $\sum_t a_t/A_t=\infty$, a strictly positive $\Delta_\gamma$ is impossible.

In fact $\Psi(y_t)\to0$. If it exceeds a fixed positive constant at arbitrarily large times, boundedness of $y_t$ and continuity give disjoint intervals $[A_s,(1+\delta)A_s]$ on which it remains positive by a fixed amount. To see this, over such an interval the mean displacement of $w$ is at most $\delta A_s+O(1)$ in norm, and its noise displacement is $o(A_s)$ by Lemma~\ref{lem:clock}. This contradicts summability.

All-positive rounds eventually cease on a failure path. At equality each cluster point must annul the nonnegative limiting terms of \eqref{eq:square}, including all slack in \eqref{eq:slack}. This gives the displayed formula and the two equalities for $b$. There are finitely many candidates, and the increments of $y_t$ go to zero. Hence the cluster point is unique. At that point $g=kR^2$, and every atom $x$ satisfies $\ip{x}{\rho_b}\ge-rR^2$ by \eqref{eq:square}. Equality forces $x=b$. In any prompt with a nonpositive margin, $kR^2\le S_i=\ell D_i\le N\ell rR^2=kR^2$, which forces every deficit to attain the maximum. In any other prompt $S_i=k m_i\ge kR^2$.
\end{proof}

\subsection{Equality at the critical margin}\label{sec:boundary}
Success is still almost sure when the margin equals the threshold. The preceding argument alone does not show this, since it permits a limiting direction where the rarest necessary corrections and the most common remaining updates have the same exponential order. Dropping the failed prompts from the drift here would assume the desired conclusion. A second issue is that a sampled response can visit an incorrect prefix and produce a step against the separator. We handle both issues by looking at motion perpendicular to a candidate direction.

Fix one of the finitely many candidates and abbreviate $\rho_b$ by $v$. A \emph{tube} means $\norm{y_t-v}<\delta$ and $A_t>A_0$, with $\delta$ small and $A_0$ large. Estimates below apply while in this tube, including the increment that exits it. Every exponent strictly above $kR^2$ at $v$ contributes a total conditional mass at most $C a_t e^{-c A_t}$ per round, by continuity and finiteness. We call these terms slack. The other terms are
\begin{itemize}
 \item copies of $b$ at every position of a failed prompt, with total mass $B_t$,
 \item atoms $x$ in the other prompts with $\ip x v=R^2$, with total mass $G_t$.
\end{itemize}
There is a failed prompt. If there is no tight atom of the second kind, the limiting mean direction per unit mass is $b$, contradicting $y_t\to v$ by Lemma~\ref{lem:clock}. In the rest of this section both kinds are present and $G_t+B_t\asymp a_t$.

\subsubsection{Two transverse coordinates}
Let $P$ be orthogonal projection onto $v^\perp$ and set
\[
 h=b+rv=Pb,\quad H_t=\ip h{w_t},\quad \xi_t=Pw_t,\quad v_x=Px
\]
for tight good atoms $x$. We have $h\ne0$ since $\ip u b>0$ and $\ip u v>0$. Moreover, $\ip h x\ge0$ for all these $x$. If $a=r$, then $h=\mu u-rv$ and $\mu\gamma=rR^2$ by the equality geometry. If $a>r$, then $\norm v=1$, so the only tight good atom is $v$. In either case $\ip h b=\norm h^2>0$.

Define the closed cone and its distance
\[
 \mathcal C=\{\xi\in v^\perp:\ip{v_x}{\xi}\ge0\text{ for every tight good }x\},
 \quad D_t=\dist(\xi_t,\mathcal C),\quad
 m'_t=\min_x\ip{v_x}{\xi_t}.
\]
Thus $h\in\mathcal C$, and for constants $C_0,c_0>0$
\begin{equation}\label{eq:hoff}
 m'_t\ge-C_0D_t,\qquad m'_t\le-c_0 D_t\quad\text{if }D_t>0 .
\end{equation}
Here is a short proof of the second bound. At the projection $p$ of $\xi$ onto $\mathcal C$, the residual $\xi-p$ belongs to the cone of negatives of the active normals, by separation of finite polyhedral cones. Otherwise a direction feasible for the active half-spaces would have positive pairing with the residual and a short move would reduce the distance. Eliminate dependent generators to express the residual as $\sum_x-b_xv_x$ with $b_x\ge0$ on an independent subset. Finitely many subsets imply $\sum b_x\le C\norm{\xi-p}$. Pairing with $\xi-p$ gives $D^2\le(-m')\sum b_x$. The first bound follows by comparison with the projection.

For sufficiently small $\delta$, the maximum deficit in every position of a failed prompt is attained by copies of $b$ alone. For good prompts, the minimum among the tight atoms equals $\ip v{w_t}+m'_t$. Using $k=rN\ell$ gives
\begin{equation}\label{eq:ratio}
 \frac{B_t}{G_t}\asymp
 \exp\big(N\ell H_t+k m'_t\big).
\end{equation}
Indeed, the two minimal costs are $-N\ell\ip b{w_t}$ and $k(\ip v{w_t}+m'_t)$. The conditional mass-weighted average of $\ip{v_x}{\xi_t}$ on the good tight terms is at most $m'_t+C$. This follows from \eqref{eq:softmin} restricted to these terms since their excess costs dominate $\ip{v_x}{\xi_t}-m'_t$.

The two coordinates have bounded jumps and conditional absolute first and second moments of their increments at most $C a_t$. They obey
\begin{align}
 \Ect\Delta H_t &\ge \norm h^2 B_t-Ca_te^{-cA_t},\label{eq:h-drift}\\
 \Ect\Delta D_t &\le -c_0G_t+C a_t/D_t+C a_te^{-c A_t}\qquad(D_t>0).
 \label{eq:d-drift}
\end{align}
For the last inequality take the current projection $p$ as a candidate at the next step. Use
$\norm{z+d}-\norm z\le\ip z d/\norm z+\norm d^2/(2\norm z)$ with $z=\xi_t-p$. The $b$ component contributes a nonpositive linear term since $\ip{\xi_t-p}h\le0$. On the good terms $\ip{\xi_t-p}{v_x}\le\ip{\xi_t}{v_x}$. Apply the average bound and \eqref{eq:hoff}.

\subsubsection{A uniform chance of escape}
We give the stopping argument in detail because a mean-drift argument alone need not rule out convergence to the candidate.

\begin{lemma}\label{lem:escape}
Conditional on any sufficiently late state in the tube, the probability of staying in it forever \emph{and} converging to $v$ is at most $3/4$.
\end{lemma}
\begin{proof}
Set $Z=H-\epsilon D$ for a small fixed $\epsilon>0$. Write $L=N\ell$. Equations \eqref{eq:h-drift}--\eqref{eq:d-drift} give, for sufficiently large $A_0$,
\begin{equation}\label{eq:up}
 \Ect\Delta Z_t\ge c_\epsilon a_t\quad\text{on }Z_t\ge0 .
\end{equation}
For large $D$ this follows by combining the two drifts and taking the cutoff independent of small $\epsilon$, using $B_t+G_t\asymp a_t$. For bounded $D$ and $H\ge0$, \eqref{eq:ratio} bounds $B_t/a_t$ below. Use $\Ect|\Delta D_t|\le Ca_t$ and take $\epsilon$ small. A uniform lower bound on $H$ along a sampled path is not needed.

Fix for now any level $M_0>0$. On $Z<M_0$, take $\epsilon\le k c_0/(2L)$. When $D$ is sufficiently large, $H<M_0+\epsilon D$ and \eqref{eq:ratio} imply
$B_t/G_t\le C e^{L M_0-kc_0 D/2}$. Hence for $D\ge D_0(M_0)$,
$\Ect\Delta D_t\le-c_2 a_t$ with $c_2>0$ independent of $M_0,\epsilon$. Taylor's inequality for bounded jumps and the conditional second moment bound give a fixed $\lambda>0$, independent of $M_0,\epsilon$, such that
\begin{equation}\label{eq:dist-exp}
 \Ect\Delta e^{\lambda D_t}\le
 \begin{cases}
 0 & D_t\ge D_0(M_0),\\
 C_{M_0}a_t & D_t<D_0(M_0)
 \end{cases}
 \qquad (Z_t<M_0).
\end{equation}
Choose $\epsilon$ also smaller than $\lambda/L$. After fixing $\epsilon$, enlarge $A_0$ as needed for \eqref{eq:up}. The same exponential argument there gives a $\lambda'>0$ for which $e^{-\lambda' Z}$ has nonpositive conditional drift on $Z\ge0$. Now fix $M_0$ so large that $e^{-\lambda'M_0}\le1/2$. None of the earlier choices requires a uniform bound on $D_0(M_0)$.

\para{Reaching the favorable region}
Start below $M_0$ at a fixed in-tube state. Stop on tube exit, $Z\ge M_0$, or $|H|\ge T$ for $T>|H_{\rm start}|$, whichever comes first. For this stopping time $\tau$,
\begin{equation}\label{eq:visits}
 \EE_{\rm start}\sum_{t<\tau}a_t\ind_{\{D_t<D_0\}}\le C_{M_0}(T+1)e^{LT}.
\end{equation}
Sums here and below start at the current state. To see this, on the indicated set \eqref{eq:ratio} yields $B_t\ge c_{M_0} a_t e^{-LT}$. Sum \eqref{eq:h-drift} using the upper bound $T+O(1)$ on stopped $H$ and $\sum a_te^{-c A_t}\le C$. First truncate all stopping times at deterministic horizons. Equation \eqref{eq:d-drift} with the large-distance bound above, $D\ge0$ and \eqref{eq:visits} similarly bounds the expected sum of $a_t$ on $D_t\ge D_0$. Consequently $\tau$ is finite almost surely by divergence of the clock.

From \eqref{eq:dist-exp} and Fatou's lemma, the probability of hitting the positive $H$ barrier without tube exit or reaching $M_0$ is at most
\[
 \big(e^{\lambda D_{\rm start}}+C_{M_0}(T+1)e^{LT}\big)
 e^{-\lambda(T-M_0)/\epsilon}\ \longrightarrow\ 0.
\]
On the other hand, $\EE_{\rm start} H_\tau\ge H_{\rm start}-C$ by \eqref{eq:h-drift}. Unless there is a tube exit, a hit of $M_0$ or a positive barrier hit, $H_\tau\le -T$. Otherwise $H_\tau\le T+O(1)$. Sending $T$ to infinity gives probability at least $1/2$ of tube exit or reaching $M_0$.

\para{After reaching the level}
Starting with $Z\ge M_0$, stop on exit or $Z\le0$. The exponential supermartingale gives probability at most $1/2$ of hitting the lower level before exit. On paths that never stop, \eqref{eq:up} and the martingale estimate of Lemma~\ref{lem:clock} give $\liminf Z_t/A_t>0$. This excludes convergence to $v$, since $Z\le H$ and $\ip h v=0$. Combining the two stages proves the lemma.
\end{proof}

For any fixed starting time, conditional probabilities of the event of staying in the tube from that time onward and converging to $v$ must tend to its indicator by martingale convergence. Lemma~\ref{lem:escape} precludes this on the event. Taking the countable union over starting times and the finite union over candidates rules out every remaining failure path up to a null set. This proves the upper assertion of Theorem~\ref{th:sharp}, including equality.

\section{Which prompts can survive together?}\label{ap:geom}
\subsection{A minimum-norm certificate}\label{sec:subsets}

The same margin geometry gives a sufficient condition on an individual data set for a proposed set of prompts to be exactly the set that survives. The result also proves sharpness.

For a nonempty set $G$ of prompts let $\rho_G$ minimize norm over the convex hull of all target differences in $G$. Put $R_G=\norm{\rho_G}$. The minimum norm vector with unit margin on $G$ is $v_G=\rho_G/R_G^2$.
\begin{theorem}[A certificate for keeping a specified set]\label{th:subset}
Suppose for every prompt $i\notin G$ we have
\begin{equation}\label{eq:strict}
 \ell D_i(v_G)>k .
\end{equation}
For \eqref{eq:group} from every finite initial vector, with strictly positive probability all prompts in $G$ succeed in the limit,
\begin{equation}\label{eq:rateset}
 \frac{w_t}{\log t}\longrightarrow v_G/k,\qquad
 p_i(w_t)=t^{-D_i(v_G)/k+o(1)}\quad (i\notin G),
\end{equation}
and every omitted prompt receives only finitely many active groups. The mean iteration has an open set of initial vectors satisfying the same limits. The result includes $G$ equal to the full set.
\end{theorem}

Thus complete success is always a possible outcome for a separable instance. Strictly below the worst-case guarantee, the issue is whether it is the only outcome up to a null set. The condition needs a convex optimization on the retained prompts and an evaluation of the deficits on the rest. When $\ell>1$, a prompt with finitely many active groups could still produce infinitely many correct responses.

\begin{proof}
Write $\rho=\rho_G$ locally and start the clock at $A_0=H\gg1$. Stop on the first $\norm{e_t}\ge\delta A_t$, where $e_t=w_t-A_t\rho$. Before stopping, for small fixed $\delta$, every margin in $G$ is positive. By homogeneity, continuity and the strict gaps in \eqref{eq:strict}, the omitted mass is at most $C a_t e^{-c A_t}$. The mean update from $G$, of mass $a_t^G$, satisfies
\[
 \ip{e_t}{\sum_{e\in G}a_{te}(x_e-\rho)}\le C a_t^G
\]
by the same minimum-margin argument as in Lemma~\ref{lem:records}. The omitted contribution is bounded by $C A_t a_t e^{-c A_t}$. The conditional quadratic remainder from the bounded increments is at most $C a_t$. Therefore
\[
 \Ect\norm{e_{t+1}}^2\le\norm{e_t}^2+C a_t,\qquad
 \PP(\text{ever stop})\le
 \delta^{-2}\big(\norm{e_0}^2/H^2+C'/H\big).
\]
For the second inequality divide by $A_{t+1}^2$, which is predictable, stop and sum, using $\sum_t a_t/A_t^2\le C/H$. This gives positive survival probability for all starts with $\norm{e_0}<\delta H/2$ and large $H$. The deterministic iteration cannot exit for such starts.

On survival $\norm{e_t}/A_t\to0$. Indeed the expansion of the unnormalized square up to the stopping time has drift bounded by $C a_t$, with centered differences of conditional variance at most $C A_t^2 a_t$. Normalize the differences by $A_t^{5/3}$ and use Lemma~\ref{lem:clock}'s argument. Hence $g(w_t)/A_t\to kR_G^2$, giving the clock and probability limits in \eqref{eq:rateset}. The conditional probabilities of omitted active groups are summable on survival, so conditional Borel--Cantelli proves the finite-count assertion.

It remains to reach such starts. We construct an auxiliary sampling law only for a finite prefix. At every step choose a minimum-$z$ atom $x_e$ among the prompts in $G$. Use its prompt, a fixed active count $j$, and failed responses that first deviate exactly at this alternative. Complete each failed suffix with the original policy from its wrong prefix. All choices on a finite prefix have positive probability under the original process.

Put $d=\eta c_j>0$. In the auxiliary process the conditional mean increment is
\[
 d\left(x_e+\sum_{l>\operatorname{pos}(e),a}\pi_{ila}x_{ila}\right).
\]
The score terms preceding the deviation cancel. The expected score of the random suffix after the mistake is zero. For the first term $\ip{w-nd\rho}{x_e-\rho}\le0$ by minimality and projection. The remaining sum has nonnegative inner product with $\rho$, and its inner product with $w$ is bounded above by a constant because $z\pi_{ila}\le C$ when $z=z_{ila}\ge0$. Bounded jumps now give
\[
 \EE_{\rm aux}\norm{w_n-nd\rho}^2\le\norm{w_0}^2+C n.
\]
For all sufficiently large $n$ some prefix ends within $\delta nd/2$ of $nd\rho$. Use $H=nd$ at that point and the conditional survival estimate. This proves reachability even when some individual updates point against the common separator.
\end{proof}

\subsection{Matching constructions with at most three prompts}\label{ap:construct}
Fix $0<\gamma<\Gamma(r)$. Take orthonormal vectors $u,e,f$, set $a=\max(r,1/2)$ and write
\[
 b=\gamma u-\sqrt{1-\gamma^2}\,e,\quad
 v=\gamma u+\frac{\sqrt{1-\gamma^2}}{2a}e,\quad
 x_\pm=v\pm\sqrt{1-\norm v^2}\, f .
\]
Use these three unit vectors $b,x_+,x_-$ as prompts, merging the last two if they agree. For a prompt with vector $x$, draw $N$ independent binary tokens with logit $\ip x w$ and require all ones. The full convex hull contains $\gamma u$ on the segment from $b$ to $v$ and lies in $\ip u x=\gamma$, giving exactly the prescribed margin. The nearest point for $G=\{x_+,x_-\}$ is $v$. Substitution gives
\[
 r\norm v^2+\ip b v
 =\frac{(2a+1)^2\gamma^2-1}{4a}-(a-r)<0 .
\]
Indeed $a=r$ or $\norm v=1$, so the norm slack in \eqref{eq:square} vanishes. This gives \eqref{eq:strict}. Apply Theorem~\ref{th:subset} to $G$ and to all prompts. This completes Theorem~\ref{th:sharp}.

\subsection{The evaluation budget can reverse the verdict on one path}
On a path in \eqref{eq:rateset}, take an omitted prompt $i$ with $\beta=D_i(v_G)/k$. With $K_t=\lceil t^\alpha\rceil$, the probability of at least one correct answer at that checkpoint tends to zero for $\alpha<\beta$ and to one for $\alpha>\beta$. This follows from
\[
 1-e^{-Kp}\le1-(1-p)^K\le Kp.
\]
No assertion at equality follows from the exponent alone. In particular, at each finite checkpoint an unbounded evaluation budget succeeds. At any fixed finite budget the same prompt tends to fail. Interchanging the limits changes the result.

\subsection{A converse for repeated binary features}\label{sec:classify}
For prompts made of binary tokens with a common logit, the test determines all possible sets of successful prompts, up to certain ties. The result needs a pairwise condition and includes cases far below the universal margin. Keep the sampling rule and arbitrary step size. Suppose prompt $i$ uses $n_i$ independent binary tokens with a common logit $z_i=\ip{x_i}{w}$ and requires all ones. Fixed intercepts would only change constants. Write $L_i=\ell n_i$ and assume that for each $i$,
\begin{equation}\label{eq:race}
 L_i\norm{x_i}^2 >
 \max_{j\ne i}\max\{L_j\ip{x_j}{x_i},-k\ip{x_j}{x_i}\}.
\end{equation}
The maximum over an empty set is $-\infty$. In particular this holds for any distinct unit vectors of equal length in tokens with $N\ell\ge k$ under \eqref{eq:margin}. Equal feature vectors with identical lengths can be merged.

\begin{theorem}[All possible outcomes under \eqref{eq:race}]\label{th:classify}
Almost surely there is a nonempty set $G$ such that $p_i\to1$ on $G$ and $p_i\to0$ off $G$. We have $w_t/\log t\to v_G/k$. Any realized set must obey
\begin{equation}\label{eq:weak}
 -L_b\ip{x_b}{v_G}\ge k\qquad (b\notin G)
\end{equation}
up to a null event. Every set with all inequalities strict has positive probability from every finite initialization, and in that outcome every omitted prompt receives only finitely many active groups almost surely.

If $\rho_G$ lies in the relative interior of the convex hull of its tight atoms $\{x_i:i\in G,\ \ip{x_i}{\rho_G}=\norm{\rho_G}^2\}$, \emph{strictness is necessary} for that set to occur with positive probability. Thus the strict test is exact if each candidate either has no ties in \eqref{eq:weak} or satisfies this relative interior condition.
\end{theorem}
Two unit atoms always meet the relative interior condition for any subset. This section does not cover vocabularies of more than two tokens or prefix dependence. The necessity part is a result for sampled updates. The mean dynamics can retain exact symmetries absent from an individual run.

\subsubsection{Proof that all signs stabilize}
Look at successive active groups, using $n$ for this index. Each finite state has positive active probability, so this chain continues forever almost surely. Conditional on the state, the chosen prompt probabilities $\pi_i^*$ satisfy
\begin{equation}\label{eq:embedded}
 \pi_i^*\asymp \frac{e^{-q_i(z_i)}}{\sum_j e^{-q_j(z_j)}},
 \qquad q_i(z)=kz_++L_i(-z)_+.
\end{equation}
An event on $i$ adds $d x_i$ where $d$ is $\eta c_J$ times the mean number of errors among failed responses. Thus $d\in[d_0,d_1]$ for fixed $0<d_0\le d_1<\infty$. These two properties suffice for the sign argument.

\begin{lemma}[Consecutive corrections]\label{lem:burst}
If $\pi_b^*\ge\epsilon>0$ and $z_b<0$, there is probability at least $c_\epsilon>0$ of choosing $b$ until $z_b\ge0$. This bound is uniform over states. From that point one can also reach any fixed positive level by further consecutive choices with a uniform positive bound depending on the level. The latter assertion holds as well when the initial $z_b\ge0$.
\end{lemma}
\begin{proof}
Along a total displacement $s x_b$ while $z_b$ is still negative, $q_b$ decreases at rate $L_b\norm{x_b}^2$. Each competitor's cost decreases at most at the corresponding rate on the right of \eqref{eq:race}, even across a sign change. Uniformly over competitors their rate disadvantage is at least some $c>0$. By \eqref{eq:embedded} the probability of another $b$ choice after $j$ such choices is at least $(1+C_\epsilon e^{-c d_0 j})^{-1}$. The infinite product is positive. The crossing jump changes all costs by bounded amounts. Hence the chance of a $b$ choice is still bounded below there. Any fixed number of further consecutive choices has a uniform positive probability by the same bounded-change observation.
\end{proof}

\begin{lemma}[Progress before an outside prompt competes]\label{lem:segment}
Fix a nonempty set $F$ and $m_n=\min_{i\in F}\ip{x_i}{w_n}$ in event time. Stop at the first $\tau$ with $m_\tau\le0$ or $\sum_{i\notin F}\pi_i^*\ge\delta$. For sufficiently small fixed $\delta>0$, there are constants $C,c>0$ uniform in the starting state and $F$ such that with probability at least $1/2$,
\[
 m_n\ge m_0+c n-C\qquad(0\le n\le\tau).
\]
\end{lemma}
\begin{proof}
Before stopping, let $E_j$ be the excess $z_i(w_j)-m_j$ if $i\in F$ was chosen and zero otherwise, and $B_j$ indicate an outside choice. Set both to zero after stopping, including at $j=\tau$. The conditional tail of $E_j$ is at most $C e^{-k x}$ at $x\ge0$ by \eqref{eq:embedded}, and the conditional mean of $B_j$ is at most $\delta$. By exponential moments and a union bound, with probability at least $1/2$ simultaneously for every integer $0\le v<n$, writing $h=n-v$,
\[
 \sum_{j=v}^{n-1}E_j\le C h+C\log(2+n),\qquad
 \sum_{j=v}^{n-1} B_j\le 2\delta h+C\log(2+n).
\]
Indeed, use a fixed exponent in $(0,k)$ for $E_j$ and exponent $1$ for $B_j$, for which the one-step moment is at most $\exp((e-1)\delta)$. Take the logarithmic coefficient large enough to sum the bounds over $n$ and the $n$ possible $v$.

For $n\le\tau$ choose $v$ maximizing $m_j-c j$ on $0\le j\le n$. For $h>0$, the common separator and the squared displacement expansion give
\begin{align*}
 \gamma^2d_0^2 h^2
 &\le\norm{w_n-w_v}^2\\
 &\le 2d_1\sum_{j=v}^{n-1}\big[(m_j-m_v)_++E_j\big]
   +2d_1^2h\sum_{j=v}^{n-1}B_j+d_1^2 h\\
 &\le (d_1 c+4d_1^2\delta)h^2+C h\log(2+n).
\end{align*}
For an inside move use $\ip{x_i}{w_v}\ge m_v$, and for an outside move use $\norm{w_j-w_v}\le d_1 h$. Choose $\delta,c$ so the quadratic coefficient is strictly smaller than the lower one. Then $h\le C\log(2+n)$, including $h=0$. Thus
$m_n\ge m_v-d_1h\ge m_0+cn-C'\log(2+n)$.
Halving $c$ absorbs the logarithm into a constant.
\end{proof}

\begin{proof}[Proof of sign stabilization]
Let $P$ be the number of prompts. Select fixed levels $H_1\ge\cdots\ge H_P$ backwards, with $H_P>C+1$ for Lemma~\ref{lem:segment}. From a set $F$ of size $j$ with $m_0\ge H_j$, use that lemma. If the favorable prefix continues forever with no stop, $m_n$ grows at least linearly. Every outside cost is at least $k m_n-O(1)$ by \eqref{eq:embedded} and the small outside probability. Thus every absolute logit grows at least linearly, and bounded jumps fix all signs.

If a stop occurs on a favorable prefix, it must be by outside competition. Some $b\notin F$ has $\pi_b^*\ge\delta/P$ and $q_b\le k m_\tau+C_1$. Use Lemma~\ref{lem:burst} to bring $z_b$ to $H_{j+1}$ if necessary. The total displacement in units of $x_b$ is at most
\[
 \frac{k m_\tau+C_1}{L_b\norm{x_b}^2}
       +\frac{H_{j+1}}{\norm{x_b}^2}+d_1 .
\]
All old margins at the end are at least $(1-a)m_\tau-C_2(1+H_{j+1})$, where
\[
 a=\max_{b\ne i}\frac{k(-\ip{x_i}{x_b})_+}{L_b\norm{x_b}^2}<1
\]
by \eqref{eq:race}. Thus $H_j$ can be chosen so these margins are at least $H_{j+1}$. Add $b$ to $F$. The prefix inequalities through the stopping index are observable at the stop. Iterating the two lemmas at most $P$ times gives a uniform positive probability of linear escape of all absolute logits from any state with at least one logit $\ge H_1$.

Such a logit is present at every sufficiently late event. Indeed $w_n-w_0$ is a nonnegative combination of atoms with coefficient sum $s_n\in[d_0 n,d_1 n]$, and
$\max_i z_i(w_n)\ge\ip{w_n}{w_n-w_0}/s_n\ge\gamma^2s_n-\norm{w_0}$.
Conditional probabilities of eventual linear escape tend to its indicator. The uniform positive lower bound forces that indicator to equal one almost surely.
\end{proof}

\subsubsection{Proof of the subset test}
Let $G$ be the eventually positive prompts. It is nonempty by the last bound. On the event that $b$ stays negative after some fixed index, $\pi_b^*\to0$, by Lemma~\ref{lem:burst} and conditional convergence of the event probabilities. Take the union over starting indices. Thus the number of outside choices is $o(n)$ by the martingale strong law for bounded differences.

With $\rho=\rho_G$, expand $\norm{w_n-s_n\rho}^2$. Outside moves contribute $o(n^2)$ in total since each contributes $O(n)$ up to time $n$. On inside moves the linear term is at most twice $d_1$ times the excess over the minimum $G$ margin by projection. These excesses total $O(n)$ almost surely by the exponential bound in Lemma~\ref{lem:segment} applied whenever $G$ is positive, with zero excess on outside moves. This uses a finite union over fixed $G$. We get $w_n/s_n\to\rho$. Since outside choice probabilities vanish, comparison of costs in \eqref{eq:embedded} proves \eqref{eq:weak}. Strict inequalities give exponentially summable probabilities in $n$. The raw waiting time for the next event is geometric with parameter $\exp[-(k\norm\rho^2+o(1))s_n]$. Its logarithm divided by $s_n$ tends almost surely to $k\norm\rho^2$, by the geometric tail and a union bound for early hits with factors $e^{\pm\epsilon s_n}$. The sum of waits has the same log rate by monotonicity of $s_n$ and $s_{n+1}-s_n\le d_1$. This yields the stated raw-time direction. Sufficiency is Theorem~\ref{th:subset}.

Suppose the relative interior condition holds and the nonempty set $B$ of outside ties in \eqref{eq:weak} occurs. All strictly slack outside prompts and all nontight inside prompts are selected only finitely often by the exponential gaps. Let $V$ be the span of $x_i-\rho$ for tight inside prompts and write the orthogonal decomposition
\[
 w_n=t_n\rho+Y_n+Z_n,\quad Y_n\in V,\quad Z_n\perp V,\rho .
\]
For tight inside atoms the minimum excess over $\ip{\rho}{w_n}$ is
$m'_n=\min_i\ip{x_i-\rho}{Y_n}\le-c\norm{Y_n}$ by relative interior. The conditional mean contribution of tight inside moves to $\ip{Y_n}{\Delta Y_n}$ is at most their expected length times $m'_n$ plus a constant, by \eqref{eq:embedded}. All other choices have total probability $o(1)$ on this event. Hence the conditional drift of $\norm{Y_n}$ is at most a strictly negative constant when $\norm{Y_n}$ is large at sufficiently late times, by the same norm inequality as in Section~\ref{sec:boundary}. Bounded martingale differences imply $\norm{Y_n}$ returns to a bounded set infinitely often, also immediate when $V=\{0\}$.

After the last slack move, $Z_n$ is a constant $Z_*$ plus a nonnegative combination of the projections of the $x_b$, $b\in B$, onto $(V+\RR\rho)^\perp$. For some $b$ in $B$ we have $\ip{x_b}{Z_n}\ge-\norm{Z_*}$, by pairing this combination with $Z_n-Z_*$. At the bounded returns of $Y_n$ this gives
\[
 q_b(z_b)=-L_b\ip{x_b}{w_n}\le k\ip{\rho}{w_n}+O(1).
\]
The minimum inside cost is $k\ip{\rho}{w_n}+O(1)$ there. The outside probability therefore cannot tend to zero, a contradiction. This finishes Theorem~\ref{th:classify}. \qed

\section{The population law}\label{ap:pop}
\subsection{Possible sizes of the surviving set}\label{sec:many}

With large jumps, a set of prompts can lose nearly half its members although every subset of about half its size recovers fully. Consider $P$ uniformly sampled one-token prompts. Let their unit vectors have every off-diagonal inner product equal to $-c$ with $0<c<1/(P-1)$. This Gram matrix is positive definite, so the prompts are jointly solvable and can even use independent coordinates in a suitable basis. Use $M=2$ with jump length $d=\eta c_1$ and initialize at zero. The exact mean iteration preserves equal logits and solves all prompts.

\begin{theorem}[Size of the surviving set]\label{th:many}
Let $j_{\min}$ be the smallest positive integer $j<P$ with $(2j-1)c>1$, or $P$ if none exists. For every fixed $d>0$, each specified subset of size at least $j_{\min}$ is the limiting set of successes with positive probability. All other sizes have probability zero.

Suppose $j_{\min}<P$ and $(2j_{\min}-3)c<1$. For constants $A,a>0$ depending on $P,c$, with probability at least $1-A e^{-a d}$ the first $j_{\min}$ active groups come from distinct prompts, these are the only prompts ever active, and exactly these prompts succeed in the limit. Conditional on this event the surviving subset is uniform.
\end{theorem}

\begin{proof}
For any set of $j$ prompts, $\rho_G$ is the uniform mean by symmetry and
\[
 \norm{\rho_G}^2=A_j=\frac{1-(j-1)c}{j},\qquad
 \ip{x_b}{\rho_G}=-c\quad(b\notin G).
\]
All tight atoms have positive coefficients. Theorem~\ref{th:classify} gives the strict test $c>A_j$, equivalent to $(2j-1)c>1$.

For the probability bound, write $u_i$ for the number of events on prompt $i$ after $n$ events. Its logit divided by $d$ is $l_i=(1+c)u_i-cn$. The next prompt is chosen with probability proportional to $\sigma(d l_i)(1-\sigma(d l_i))\asymp e^{-d|l_i|}$ with absolute comparison constants. Here $\sigma(z)=(1+e^{-z})^{-1}$. For $1\le n<j_{\min}$, if choices so far are distinct the unused prompts have smaller absolute logit, since $(2n-1)c<1$. Thus the first $j_{\min}$ choices are distinct except with probability $O(e^{-a d})$.

Call them the selected prompts. For any fixed further number of events, except with probability $O(e^{-a d})$ they continue by increasing a smallest count among the selected prompts. Indeed, in such a balanced configuration write $n=m j_{\min}+b$ with $m\ge1,\ 0\le b<j_{\min}$. The smallest count $m$ has scaled logit
\[
 l=m(1-(j_{\min}-1)c)-cb .
\]
Its absolute value is strictly less than $cn$. If $l\ge0$ use $l\le n A_{j_{\min}}<cn$, and if $l<0$ use $m>0$. When $b>0$, the larger count has logit $l+1+c$. We have $l\ge1-2(j_{\min}-1)c>-(1+c)/2$ because $(2j_{\min}-3)c<1$ and $j_{\min}\ge2$. Thus $|l|<|l+1+c|$ even when $l<0$. The minimum of these finitely many strict gaps over any fixed initial stretch is positive.

Choose a small $\delta>0$ and a large fixed $n_0$ divisible by $j_{\min}$. From the balanced start at $n_0$ maintain the inequalities
\[
 u_i\le n/j_{\min}+\delta n+1\quad(i\text{ selected}),\qquad
 u_i=0\quad(i\text{ unselected}).
\]
As long as these hold, the selected minimum count is at least $n/j_{\min}-(j_{\min}-1)(\delta n+1)$ and every selected logit is at least $d n A_{j_{\min}}/2$ with these choices of $\delta,n_0$. Their minimum is at most $d n A_{j_{\min}}$. A violation requires either an unselected choice or selection of a count above $n/j_{\min}+\delta n$. The conditional probability of either is at most
\[
 C\big(e^{-d n(c-A_{j_{\min}})}+e^{-d n(1+c)\delta}\big).
\]
Summing from $n_0$ yields $O(e^{-a d})$ for $d\ge1$. Adjust constants for smaller $d$. The maintained inequalities imply the stated limits, and exchangeability proves uniformity.
\end{proof}

\para{Tests on pairs or on small subsets would not detect the loss}
Take $P=2m+1$ with $1/P<c<1/(P-1)$. Then $j_{\min}=m+1$. Every subproblem of at most $m+1$ prompts succeeds almost surely, from any finite start. Yet on the full set the fraction lost tends to $m/(2m+1)$ in probability as $d\to\infty$ after taking the training limit. Then $m\to\infty$ gives loss of nearly half with pairwise inner products tending uniformly to zero. The constants in the probability bound are not uniform in $m$. This conclusion makes no prediction about interchanging the limits. The full margin $\sqrt{(1-(P-1)c)/P}$ is small, as required by Theorem~\ref{th:sharp}.

\subsection{From finitely many events to the count equations}\label{ap:compact}
We give the details of the interchange of limits. Constants in this section can depend on $d,s$ and the rule but not on $P$. The activity satisfies
\[
 h(z)\asymp e^{-kz_+-\ell(-z)_+},\quad
 (\log h)'(+\infty)=-k,\qquad (\log h)'(-\infty)=\ell,
\]
where the last two expressions denote limits of the derivative. Indeed the log derivative is a weighted average of $j-M\sigma(z)$ over the active counts. The largest count dominates at $+\infty$, the smallest at $-\infty$. The function and its derivative are bounded. We will only use the derivative limits at the tails. With several active counts the log derivative need not be bounded below by $-k$ everywhere. For example, with $M=12$, active counts 4 and 11, and $\sigma(z)=3/5$, the log derivative is $-14309/12445<-1=-k$.

For any fixed time interval, \eqref{eq:fluid} has a unique probability solution with mean count $t$. Indeed the right side is locally Lipschitz on $\ell^1$ where $H>0$. The transition rates are nonnegative and total mass is conserved. One can see positivity by using the integrating factor successively from coordinate zero. The mean follows by summing the equations for the probabilities of reaching each positive count, then using monotone convergence. It keeps at least half the mass below $2t+1$, giving a positive lower bound on $H$ on compact times and hence continuation. This argument can also be applied up to any first loss of positivity of the denominator.

For finite $P$, let $u_i(n)$ be the number of active groups of prompt $i$ by event $n$, $X_i=(1+s/P)u_i(n)$, and put
\[
 H_n=P^{-1}\sum_i h(d(X_i-st)),\qquad
 W_n=st-\frac{\log H_n}{kd}.
\]
The choice probability of $i$ is its summand divided by $P H_n$. The empirical distribution converges in probability to $f(t)$ in $\ell^1$, uniformly on each compact interval. Here are details. Its expected change per event times $P$ is the displayed right side with the extra factor $1+s/P$ on the count in each logit. Bounded derivatives, the exact empirical mean $t$, and the compact lower bound on $H_n$ make the $\ell^1$ error $O(1/P)$ on such intervals. For any fixed number of coordinates the martingale remainders in the sums go to zero uniformly by the second moment maximal inequality, since the jumps are $O(1/P)$. In the tail after coordinate $B$, the empirical and limiting masses are at most $t/B$ and the summed drift norms are $O(1/B)$ on compact intervals, by the same mean and denominator bounds. Compare the integral equations, use Lipschitz continuity and Gronwall's inequality, then let $B\to\infty$. In particular $W_n$ converges there uniformly to
$W(t)=st-(\log H(t))/(kd)$.

\subsection{A bound that keeps the two signs apart}
Fix $0<\epsilon<(1-s)/5$. For every large $T$, except on an event of probability $O(e^{-aT})$ for some $a>0$ independent of $P$,
\begin{equation}\label{eq:record}
 \max_{0\le n\le \lfloor PT\rfloor} W_n\ \ge\ (1-\epsilon)T .
\end{equation}
Indeed whenever $W_n\le(1-\epsilon)T$, the conditional probability of increasing any $X_i\ge(1-\epsilon/2)T$ is at most $C e^{-kd\epsilon T/2}$ after summing over all such indices. This follows directly from the definition of $W_n$. If the maximum never exceeds the bound, order $PT$ such moves must occur, since the average $X_i$ at the end is at least $T-1/P$, and a crossing step has size at most two. Markov's inequality proves \eqref{eq:record}. The corresponding deterministic bound for $\max_{v\le T}W(v)$ follows from compact convergence.

We next transfer the bound on a maximum to the current time. Put $z_m=d(m-st)$, $g_m=f_m h_m$, $a(z)=-ds(\log h)'(z)$, with $g_{-1}=0$. The equations give
\[
 g'_m=a(z_m)g_m+\frac{h_m}{H}(g_{m-1}-g_m).
\]
Fix $\xi=kd\epsilon$ and $A(z)=1+\sigma(z)$. For some constant $h_*>0$, independent of $m,T$, whenever $H\le h_*$,
\begin{equation}\label{eq:weighted}
 kds+\xi-ds\frac{A'(z)}{A(z)}
 \ \ge\ a(z)-\frac{h(z)}{H}\left(1-\frac{A(z-d)}{A(z)}\right)
 \qquad(z\in\RR).
\end{equation}
Indeed outside a fixed compact interval the first term on the right is at most $kds+\xi/2$ by the derivative limits, and $dsA'/A\le \xi/2$. On the compact interval $h(z)(1-A(z-d)/A(z))$ has a positive minimum. Decreasing $h_*$ proves the claim.

Let $v$ maximize $W$ through $T$. Then $H(v)\le e^{-kd[(1-\epsilon)T-sv]}<h_*$ for large $T$. Up to the first subsequent time $H=h_*$ or time $T$, the functions
\[
 B_m(t)=H(v)e^{(kds+\xi)(t-v)}A(z_m(t))
\]
are supersolutions by \eqref{eq:weighted}. They dominate $g_m$ at $v$, hence throughout this interval by scalar comparison inductively from $m=0$. Each is at most $2e^{-kd(1-2\epsilon-s)T}$. Sum the bound for $m\le 2T+1$. The remaining terms sum to at most $C e^{-kd(2-s)T}$ since $t\le T$. This rules out hitting $h_*$ and proves
\begin{equation}\label{eq:decay}
 H(T)\le C(1+T)e^{-kd(1-2\epsilon-s)T}.
\end{equation}
Only strict positivity of the decay exponent is needed.

In particular, for a small $\delta\in(0,s)$, the total mass in $|m-st|\le\delta t+2$ is $O(e^{-a' t})$ for some $a'>0$, by the lower bound on $h$ there. On the negative side there is also a uniform exponential count tail:
\begin{equation}\label{eq:neg}
 \sup_{t:\,m\le st} f_m(t)\le C e^{-b_0m}\qquad (m\ge0)
\end{equation}
for a $b_0>0$. To prove it, take $t_m=m/(s-\delta)$. Up to $t_m$ in this region use the preceding central estimate. For $t\ge t_m$ the ratio $h_{m-1}/h_m$ is $e^{-\ell d}(1+O(e^{-d\delta t_m}))$ by the leading nonzero term of $h$ at $-\infty$. It is at most some $\theta<1$ for all large $m$. The scalar equation then bounds $\sup_{t\ge t_m} f_m(t)$ by the larger of $f_m(t_m)$ and $\theta\sup_{t\ge t_{m-1}} f_{m-1}(t)$. Induction gives \eqref{eq:neg}.

Each fixed cumulative probability $\sum_{j\le m}f_j(t)$ decreases in $t$, so every $f_m$ has a limit. Dominated convergence using \eqref{eq:neg} proves the two formulas for $L$ agree, and gives a uniformly bounded first moment on the negative side. Write $g=1-L$. Also
\begin{equation}\label{eq:plusmass}
 \sum_{m\ge st} f_m(t)\le g+C e^{-a't}.
\end{equation}
Indeed this mass increases between successive integer crossings of $st$, and its possible decreases thereafter sum to at most the central bound at those crossing times, with an adjustment of constants.

\subsection{The strict inequalities}\label{ap:strictgap}
By the equation for $f_0$, $Z>0$ is equivalent to integrability of $h_0/H$ over $[0,\infty)$. If this fails, then $\int h_m/H=\infty$ for every fixed $m$, since $h_m/h_0\to e^{\ell dm}$. No $f_m$ can have a positive limit, because $\int f_m h_m/H\le1$ is the total outward flux at count $m$. Thus $g=1$. When $q<1$ this is impossible. Choose $1<\beta<1/q$. By the mean count and convergence of sign masses, a fraction bounded below has $st\le m\le \beta t$ for all large $t$. Then $H(t)\ge C_0 e^{-kd(\beta-s)t}$ for $C_0>0$, making $h_0/H$ integrable since $k(\beta-s)<\ell s$.

Conversely suppose $Z>0$. Every fixed count has a positive limiting mass. It receives positive mass by time one and has finite integrated subsequent exit rate. We prove $g>q$, including strictness. For any fixed large $R>0$,
\[
 \sum_m (m-t/q+R)_+ f_m(t)\longrightarrow 0.
\]
To see this, bound the excess by the integrated number of jumps at counts $m\ge t/q-R-1$ over $0\le v\le t$. At those counts $m>sv$ for large $t$, so the integrand is at most
\[
 C_R\, e^{-d(k+\ell)s(t-v)}\,h_0(v)/H(v).
\]
This follows by comparing the positive-tail rate to $h_0$ and using $k/q=(k+\ell)s$. The integral tends to zero by domination. Bounding the mean on the positive side by this excess plus $(t/q-R)$ times \eqref{eq:plusmass}, and writing $C_-$ for the bounded negative-side first moment, gives
\[
 t\le C_-+(t/q-R)(g+O(e^{-a't}))+o(1).
\]
Thus $g\ge q$, and equality is impossible by choosing $R$ large. This also proves $Z=0$ and $g=1$ when $q\ge1$.

\subsection{Passing to infinite training}\label{ap:terminal}
For sufficiently large $P$, \eqref{eq:race} holds. A retained set of size $m_G$ with $m_G<P$ has $\rho_G$ the uniform average, so the strict test for each omission is
\[
 \ell c> k(1-(m_G-1)c)/m_G,\quad\text{equivalently}\quad m_G/P>q(1+c).
\]
Theorem~\ref{th:classify} applies including the relative interior condition. Omitted prompts have finite totals, and any finite total gives loss because the other counts increase indefinitely. This proves the finite-$P$ assertion for $q\ge1$. Assume henceforth $q<1$.

\para{Few additional losses are possible}
For a large $T$, take $T_j=T \lambda_{\rm rec}^j$ with $1<\lambda_{\rm rec}<(1-2\epsilon)/s$. Let $n_j$ be the earliest index attaining the maximum in \eqref{eq:record} through $T_j$. These indices are nondecreasing. With probability at least $1-Ce^{-a_1 T}$ all the record bounds hold by summation over $j$. At $n_j$ the fraction of prompts with nonnegative logits but $X_i<(1-2\epsilon)T_j$ is at most $C e^{-kd\epsilon T_j}$: divide $H_{n_j}$ by the lower bound on their individual rates. Every remaining nonnegative logit stays positive through $T_{j+1}$ since $X_i$ cannot decrease and $sT_{j+1}<(1-2\epsilon)T_j$. Passing through all records costs at most a total fraction $C e^{-a_2 T}$.

The first record time $n_0/P$ here lies in $[c_0T,T]$ for a constant $c_0>0$. Indeed at every time $v=n/P$ at least half the counts are at most $2v+1$, giving $W_n\le C(1+v)$. For fixed $T$, uniform compact convergence therefore puts the nonnegative fraction at this record above $g-o_T(1)-o_{\PP}(1)$ by convergence of the sign masses. The possible one-count shift from $X_i=(1+s/P)u_i$ is covered by the central estimate. Thus for each $\delta>0$, $\PP(L_P>L+\delta)\to0$ upon taking $P\to\infty$ and then $T\to\infty$.

\para{Few low-count prompts can return late}
Choose $\alpha$ strictly between $q$ and $g$, then $1/\alpha<\beta<1/q$. For every fixed integer $B$, at time $\lfloor PT\rfloor$ at least $\alpha P$ prompts have count at least $B$ with probability tending to one for sufficiently large fixed $T$, by compact convergence and the sign limit. This condition persists. At each later $n$ at least $(\alpha-1/\beta)P$ counts lie in $[B,\beta t]$ by the mean. Write $\pi_i$ for the conditional probability of choosing prompt $i$ next, and fix $m_0<B$. For some constants $C_{m_0},a_4>0$ independent of $B,P,T$ at large $P,T$,
\begin{equation}\label{eq:charging}
 \sum_{i:u_i\le m_0}\pi_i
 \le C_{m_0}\left(e^{-a_4 t}
       +\sum_{i:u_i\ge B}\pi_i e^{-\ell d u_i}\right).
\end{equation}
Indeed a count at most $m_0$ has rate at most $C_{m_0} h(-dst)$. In the indicated band $[B,\beta t]$, a count with a positive logit has rate at least $C_0 h(-dst)e^{a_4 t}$ since $k(1+s/P)\beta<(k+\ell)s$ by a fixed gap. A negative one has rate at least $C_0 h(-dst)e^{\ell d u_i}$. Compare each of the band rates with the low-count rates, multiply by the corresponding inverse factor, and average over the band.

After summing in expectation, the second term is particularly useful. Each prompt can be chosen from count $m$ only once. The expected number of future choices of low counts divided by $P$, conditional on a starting state meeting the band condition, is therefore at most
\[
 C'_{m_0}\big(e^{-a_4 T}+e^{-\ell d B}\big).
\]
Use the martingale compensator identity, equivalently conditional expectation at each step followed by monotone convergence. By Markov's inequality, compact convergence and first choosing $B$ and then $T$ sufficiently large, the terminal fraction of counts at most $m_0$ converges in probability to $\sum_{m\le m_0} f_m(\infty)$. At $m_0=0$ this yields the limit for $Z_P$. Letting $m_0$ increase gives the lower bound for $L_P$. This completes Theorem~\ref{th:fluid}.\qed

\subsection{Identical early updates and opposite outcomes}\label{ap:early}
Two rules with opposite outcomes can be almost indistinguishable at the start. Take $M=3$, $s=2/3$ and either accept only a single success or only a single failure. The first policy solves every prompt almost surely, while the second loses a positive fraction. Both have initial activity probability $3/8$ and identical first-step distributions. More strongly, the laws of the prompt indices and parameter sequence through any $T=o(\sqrt P)$ raw rounds have total variation distance tending to zero. To couple them, draw the same prompt each round. Repeats have probability at most $T(T-1)/(2P)$. For an unvisited prompt, as long as the histories agree, the common logit is bounded by $dsT/P$ in absolute value. The two activation probabilities agree at zero and have bounded derivatives, so coupling the activity indicators fails with probability $O(T/P)$ per round. On agreement the parameter increments coincide. Sum over rounds. This is a statement about the indicated observations. The joint record of success counts and update decisions would reveal which rule is used.

On the raw scale of $\tau$ groups per prompt one can make finite predictions by solving $dt/d\tau=H(t)$ with $t(0)=0$ and evaluating \eqref{eq:fluid} there. The conditional event probability is $H_n$ until the next event. The centered event count divided by $P$ vanishes uniformly over a bounded raw interval by the same martingale estimate. Compact convergence and the Lipschitz property of $H$ there give this change of time. Thus a single system predicts both the frequency of missing updates and the true success metrics at fixed raw budgets.

\subsection{The same law holds for balanced, bounded pairwise effects}\label{sec:regular}
The limiting fractions depend on the total interference in each row, provided the individual entries stay bounded. The entries can vary by the full scale of the interaction, and some pairs can help each other.

\begin{corollary}[Balanced total interference]\label{cor:regular}
Keep the one-bit model, uniform sampling, common jump $d>0$ and zero start of Theorem~\ref{th:fluid}. Let the Gram matrix have diagonal one and off-diagonal entries $-a_{ij}/P$, where $a_{ii}=0$, $a_{ij}=a_{ji}$ and, for fixed $0<s<1$ and $b<1$,
\begin{equation}\label{eq:balance}
 |a_{ij}|\le b,\qquad
 \max_i\left|P^{-1}\sum_j a_{ij}-s\right|\longrightarrow0.
\end{equation}
The same limits $L,Z$ from the same equations hold, including their strict inequalities when $q<1$. This asserts convergence of fractions. At the critical $q=1$ it does not assert the absence of any loss at all sufficiently large finite sizes.
\end{corollary}

For example, split prompts into four equal groups. Use inner products $+0.10/P$ within each group and $-0.94/P$ across groups. Then $s=0.68$. No replacement of positive inner products by zero is called for. The relevant average is a signed row sum, uniformly over rows.

\begin{proof}
Write $\mathbf{Q}$ for the Gram matrix. Its eigenvalues lie in $[1-b,1+b]$ by the absolute row sums of $\mathbf{Q}-I$. The classification in Theorem~\ref{th:classify} applies at large $P$. Use the event counts $u_i(n)$, put $t=n/P$ and define the scaled logits
\[
 y_n=\sum_i u_i(n)x_i,\quad
 l_i=\ip{x_i}{y_n}=u_i(n)-P^{-1}\sum_j a_{ij}u_j(n).
\]
As before $H_n$ is the average of $h(d l_i)$. Always $|l_i-u_i|\le bt$ and $H_n\ge c_0e^{-C t}$ by the mean count.

\para{Finite times}
For each fixed $T$, the counts up to $PT$ events can be coupled with independent inhomogeneous birth chains $m_i(t)$ having rates $h_m(t)/H(t)$ at $m$, initially zero, so that
\begin{equation}\label{eq:coupled}
 \sup_{t\le T}P^{-1}\sum_i |u_i(\lfloor Pt\rfloor)-m_i(t)|
       \longrightarrow0\qquad\text{in probability}.
\end{equation}
Their one-time law is \eqref{eq:fluid} by the forward equations with the given deterministic denominator. To verify the coupling, first use continuous time with individual rates $h(d l_i)/H_n$, where $n$ is now the total count so far. These rates sum to $P$. Stop at $2P(T+1)$ moves, so both denominators are bounded below. For each index use a common Poisson process with independent uniform marks, at a fixed upper rate on this interval, accepting points below each of the two respective rates divided by that upper rate. Independent chains use independent processes across indices.

The expected fraction of discrepancies, counting every unmatched jump up to time $t$ before stopping, is bounded by $C_T$ times the integral up to $t$ of this same quantity plus $o(1)$ uniformly on the interval. Indeed at any time $v\le T$ the average absolute rate difference is bounded by $C_T$ times the average count discrepancy plus
\[
 C_T\left(
 \frac1P\sum_i\left|\frac1P\sum_j a_{ij}m_j(v)-sv\right|
 +\left|\frac1P\sum_i h_{m_i(v)}(v)-H(v)\right|\right).
\]
Use Lipschitz continuity, bounded entries and the lower bounds on the denominators. The last display has expectation $o(1)$ by \eqref{eq:balance}, independence, mean $v$ and a uniform second moment bound from the bounded birth rates. Gronwall's inequality proves the stopped claim. The total event clock before stopping is Poisson of rate $P$, hence differs uniformly from $Pt$ by $o_{\PP}(P)$ and does not stop by $T$ with high probability. Changing an event index by one changes the sum of count differences by at most one, proving \eqref{eq:coupled}.

The empirical sign fraction follows uniformly at large times on a fixed compact interval, up to the mass with $|m-st|\le 1$. For clarity, the averaged logit discrepancy tends to zero uniformly there by \eqref{eq:coupled} and the first term in parentheses above. For uniformity of the independent-chain estimates, work on a finite time mesh and bound intermediate changes by the total fraction of jumps in each mesh interval, whose limit is its length. Apply the same argument to the empirical distribution in $\ell^1$, truncating its tail by the mean. At any fixed $T$ with $sT$ nonintegral the empirical positive set thus differs in $o_{\PP}(P)$ indices from $\{i:m_i(T)>sT\}$.

\para{Protecting positive prompts}
Use \eqref{eq:record} with $W_n=bt-\log H_n/(kd)$, with $u_i$ in place of $X_i$, and $\epsilon$ small compared with $1-b$. The same proof works because $l_i\ge u_i-bt$. At a record through time $T$, all but an exponentially small fraction of the nonnegative prompts have $l_i\ge (1-2\epsilon)T-bn/P$. The scaled logit can fall at most $b/P$ per event. Thus the geometric sequence of records still protects these prompts by taking $\lambda_{\rm rec}<(1-2\epsilon)/b$. As before the first record time is in $[c_0 T,T]$ with $c_0>0$. Compact convergence and the central mass bound for \eqref{eq:fluid} show that at least $g-o_T(1)-o_{\PP}(1)$ of all prompts are positive at time $T$ and stay positive thereafter, apart from exceptional probability tending to zero in the same order of limits. If $g=1$ this gives $L_P\to0$ in probability. For signed interactions a prompt can succeed without ever being chosen. Bound $Z_P$ separately by the zero-count fraction at any fixed time, whose limit tends to zero. This proves both assertions for $g=1$.

\para{Initial control at a late, fixed time}
Now $g>q$ and $q<1$. The count law has the further property
\[
 \sum_m f_m(t)\left(m/t-\ind_{\{m\ge st\}}/g\right)^2\longrightarrow0 .
\]
Indeed for $\beta>1/g$, a fraction bounded below has $st\le m\le\beta t$ at large times by the mean. Thus $H(t)\ge c_\beta e^{-kd(\beta-s)t}$ for all times. At counts $m\ge\beta t-1$ up to time $t$, the individual birth rate at time $v\le t$ is at most $C_\beta e^{-kd(m-\beta v)}$. Integrating the incoming flux to counts beyond $\beta t$ gives a geometric bound on the excess tail, uniform in $t$. In particular the upper limit of the second moment of $m/t$ is at most $g\beta^2$ using \eqref{eq:neg} on the negative side. Let $\beta$ decrease to $1/g$, and use mean $t$ and the bounded negative-side first moment to obtain the claim.

Choose a small tolerance $\delta>0$. Take $T$ large and fixed with $sT$ a half-integer, $n_0=\lfloor PT\rfloor$, and let $G$ be the positive set then, $m_G=|G|$, $\rho=m_G^{-1}\sum_{i\in G}x_i$. Up to probability arbitrarily small by taking first $T$ and then $P$ large, we have
\begin{align}
 |m_G/P-g|&\le\delta,\qquad
 \max_i\left|P^{-1}\sum_{j\in G}a_{ij}-sg\right|\le\delta,\notag\\
 \norm{y_{n_0}-n_0\rho}^2&\le \delta n_0^2/P .\label{eq:startgraph}
\end{align}
For the row estimate use independent indicators at $T$, Hoeffding's inequality and a union bound over $P$ rows, then the small symmetric difference above. For the last estimate apply the second moment property and $\norm{\mathbf{Q}}\le1+b$. At fixed $T$ the empirical second moments converge as well, by truncation: before the Poisson stopping level each count is dominated by a Poisson count of bounded rate, giving uniform integrability of its square. The sign protection already proved implies at most $3\delta P$ members of $G$ ever become nonpositive afterwards. Finally fix a count cutoff $B$ large enough, before choosing $T$, that at most $\delta P$ outside prompts initially exceed $B$, by \eqref{eq:neg} and compact convergence.

\para{Maintaining the row estimates}
Stop the next argument the first time more than $2\delta P$ outside prompts exceed $B$. Until this stop, including its last move, the total number of outside moves since $n_0$ is at most $C\delta n$ with high probability, uniformly in $n\ge n_0$. Here and below the constants multiplying $\delta$ do not depend on $B,T,P,\delta$. To check this, the chance of selecting any count above $Rt-1$ at any time $t$ is at most $Ce^{-c_0t}$ for a large fixed $R$ by $l_i\ge u_i-bt$ and $H_n\ge c_0 e^{-Ct}$. The expected total number of such choices is $O(P)$. With probability $1-O(1/(\delta T))$ it is at most $\delta PT$. At any $n\ge n_0$, the total count on the outside is therefore at most
$BP+(2\delta P+1)(Rt+1)+\delta PT$.
Take $T$ sufficiently large compared with $B/\delta$.

Write $I$ for the next chosen prompt. As long as at most $3\delta P$ members of $G$ are nonpositive,
\[
 \EE_n\, l_I\le\ip{y_n}{\rho}+C+C\delta t .
\]
In fact the average $m$ of $l_i$ over the positive members of $G$ is at most $\ip{y_n}{\rho}+C\delta t$ since $l_i\ge-bt$ and $\sum_i|l_i|\le(1+b)n$. Jensen's inequality on this positive set gives $H_n\ge c_0e^{-kd m}$. The conditional expected excess $(l_I-m)_+$ is bounded by summing the exponential upper bound. Also \eqref{eq:startgraph} gives
\[
 -\ip{\rho}{x_I-\rho}\le (2\delta+\ind_{\{I\notin G\}})/m_G .
\]
Expand $\norm{y_{n+1}-(n+1)\rho}^2$ and sum both estimates. The squared jumps cost at most $4n$. The martingale from $l_I-\EE_n l_I$ is $o_{\PP}(n^2/P)$ uniformly for $n\ge n_0$: its conditional second moment is $O(1+t^2)$ by the lower bound $-bt$ and the exponentially small tail beyond a sufficiently large multiple of $1+t$. Apply the second moment maximal inequality up to $2^{j+1}n_0$ with threshold proportional to $(2^j n_0)^2/P$ and sum over $j\ge0$. Along states satisfying the preceding bounds this proves, through the stop,
\[
 \norm{y_n-n\rho}^2\le C\delta n^2/P .
\]
The sign and count estimates used here need not be conditioned on as future events. They are pathwise bounds applied after the unconditional martingale estimate.

The lower eigenvalue $1-b$ now bounds the squared count deviation from $n/m_G$ on $G$ and zero elsewhere. By Cauchy--Schwarz and \eqref{eq:startgraph}, simultaneously for all $i$,
\begin{equation}\label{eq:graphclose}
 \left|P^{-1}\sum_j a_{ij}u_j(n)-st\right|\le C'\sqrt\delta\,t .
\end{equation}

\para{Excluding late returns}
Choose $1/g<\beta<1/q$. When the above bounds hold, a fraction bounded below of all prompts have positive logit and count at most $\beta t$ by the mean. The choice probability of any count at most $B$, summed over such prompts, is at most
\[
 C_B\exp\{-d[\ell(s-C'\sqrt\delta)-k(\beta-s+C'\sqrt\delta)]t\}
\]
by \eqref{eq:graphclose}. The bracket is positive for small enough $\delta$. Sum in expectation only on rounds satisfying the current bounds and before the stop. The expected number divided by $P$ is $O_B(e^{-aT})$. Reaching the stop on the good paths would require at least $\delta P$ such moves. Markov's inequality therefore rules it out up to vanishing probability. It also bounds the fraction of zero counts at $T$ that can ever change. At most $2\delta P$ outside prompts can end with more than $B$ moves. All others outside tend to fail by \eqref{eq:graphclose}. Together with protection of $G$, this proves the two limits by sending $\delta$ to zero.
\end{proof}

\para{The global average alone can give the wrong side of the threshold}
Take $P$ divisible by ten. On the first $0.7P$ prompts use inner products $-0.9/P$, and make the remaining prompts orthogonal to these and to each other. With two sampled responses the first block is exactly the model of Theorem~\ref{th:fluid} with $s=0.63$. Its subsequence of attempts has the same law by independence of the schedule. Its limiting loss fraction is strictly positive. The remaining prompts succeed almost surely. But the average of the row sums of $a_{ij}/P$ tends to $0.441<1/2$, for which an equal-angle design loses no prompts. Thus using a single global mean without controlling the row sums would give the wrong prediction, even with all interactions nonpositive.

\section{Full coverage and permanent loss}\label{sec:small}
\subsection{The general result for shrinking steps}

Late losses persist for a range of steps proportional to $1/\log P$. Theorem~\ref{th:fluid} fixes $d$ first. We now let $d=d_P\to0$ with $P\to\infty$. At a critical scaling the number of prompts that never get an update has a Poisson limit. Even on the scale at which this number vanishes, many previously updated prompts can be lost.

Use the equiangular model with two responses and $1/2<s<1$. Set $h(z)=2\sigma(z)(1-\sigma(z))$, $y=(1-s)x$, $F(x)=h(-sx)/h(y)$ and
\begin{align}
 I&=\int_0^\infty F(x)\,dx
 =\frac1s\left(1+\frac{\pi a}{\sin(\pi a)}\right),\qquad a=(1-s)/s,\notag\\
 V'(x)&=1+2(\log h)'(y)V(x),\qquad V(0)=0,\notag\\
 C_*&=-\frac12\int_0^\infty F(x)\frac{h''(y)}{h(y)}V(x)\,dx .\label{eq:smallconstant}
\end{align}
Here $V\le x$ and $F$ decays exponentially. The formula for $I$ follows by writing $F=(1+\cosh((1-s)x))/(2\cosh^2(sx/2))$ and using the beta integral $\int_0^\infty u^a/(1+u)^2\,du=\pi a/\sin(\pi a)$.

To bound losses, define a second constant
\begin{equation}\label{eq:tilt}
 \Lambda(t)=\sum_{m\ge1}\frac{t^m}{m^2},\qquad
 J_{\rm clk}=\max_{0\le t<1}\{It-\Lambda(t)\}.
\end{equation}
The maximizer belongs to $(0,1)$ since $\Lambda'(t)=-\log(1-t)/t$ increases from one to infinity and $I>1$. Thus $0<J_{\rm clk}<I-1$ by $\Lambda(t)\ge t$.

\begin{theorem}[\thm{th:repeated} restated]\label{th:small}
In this joint limit $L_P\to0$ in probability. If $d\log P\to0$, with probability tending to one every prompt succeeds. If
\[
 \log P-I/d-C_*\longrightarrow\log\mu,\qquad 0<\mu<\infty ,
\]
then
\begin{equation}\label{eq:poisson}
 P Z_P\Rightarrow\operatorname{Poisson}(\mu),\qquad
 \PP\{P(L_P-Z_P)\ge e^{b/d}\}\longrightarrow1\quad(0<b<I-J_{\rm clk}).
\end{equation}
If $d\log P\to \kappa>I$, $P Z_P$ diverges in probability. If $d\log P\to \kappa\in(J_{\rm clk},I)$, there exist constants $T,\rho_0>0$ such that for each fixed $0<b<\kappa-J_{\rm clk}$,
\begin{equation}\label{eq:manyupdates}
 \PP\left\{ \min_i u_i(\lceil TP/d\rceil)\ge \lceil\rho_0/d\rceil,\quad
 P L_P\ge e^{b/d}\right\}\longrightarrow1 ,
\end{equation}
where $u_i(n)$ counts updates to prompt $i$ among the first $n$ active groups.
\end{theorem}
For example, take $s=0.9$ and $d=1/\log P$. After $\lceil 5P\log P\rceil$ updates, \emph{each} prompt has received at least $\lceil0.4\log P\rceil$ updates, yet at least $P^{0.27}$ prompts are permanently lost, with probability tending to one. The number of updates alone cannot certify eventual success. The Poisson window concerns the count of prompts with zero updates. Its shift $C_*$ comes from the variance of the individual update counts.

\subsection{A common random threshold}\label{ap:clock}
Write $A=1+s/P$, $\Delta=d/P$, $x=n\Delta$, and $D_i=d u_i-x$ where $u_i$ is the count after $n$ events. The logits are $z_i=(A-s)x+A D_i$. Let bars denote empirical means, $H_n=\overline{h(z_i)}$, $r_i=h(z_i)/H_n$. The next index has probabilities $r_i/P$.

Give each prompt an independent unit-rate Poisson clock, with successive independent exponential requirements $E_{i,j}$, $j=0,1,\ldots$. Advance its internal time at rate $h(z_i)$ until the first clock rings, update the chosen index and continue. Conditional memorylessness gives the desired chain. The common elapsed interval is $R_n/(P H_n)$ with conditionally unit-exponential $R_n$. The $R_n$ are iid, though not independent of the entire array of clock requirements. The construction continues through infinitely many events since rates are bounded. Define
\[
 B_{P,d}=\sum_{n\ge0}\Delta R_n\,\frac{h(-sx)}{H_n}.
\]
A prompt never updated has $d E_{i,0}\ge B_{P,d}$, and the strict inequality is sufficient. Moreover
\begin{equation}\label{eq:lower-clock}
 d\sum_{j\ge0} e^{-d A j}E_{i,j} > B_{P,d}
 \quad\Longrightarrow\quad i\text{ is lost}.
\end{equation}
Indeed at count $j$, $h(z_i)\le e^{d A j}h(-sx)$ since $|(\log h)'|\le1$. An infinite number of rings would require at least the displayed cost. Finitely many rings imply $z_i\to-\infty$.

\subsection{A uniform bound after large scaled times}
We record two estimates, with constants independent of $P,d$ for $P$ large and $0<d\le1$. For any fixed $B$, on $0\le x\le B$ we have $H_n\ge c_B>0$ by the mean count. On the same interval,
\[
 \sup_{x\le B}\overline{D_i^2}=O_{\PP}(d).
\]
In fact the conditional drift of this mean square divided by $\Delta$ is $d(1-1/P)+2\overline{D_i r_i}\le d+C_B\overline{D_i^2}$ by Lipschitz continuity and $\overline{D_i}=0$. Stopping at a first crossing and applying the discrete Gronwall inequality proves the estimate.

Apply the record proof of \eqref{eq:record} to the scaled variable $s x-\log H_n$ on $0\le x\le B$. Except with probability $O(e^{-c B})$ its maximum is at least $(1-\epsilon)B$. Indeed before that level, selecting an index with $d A u_i\ge(1-\epsilon/2)B$ has total probability at most $C e^{-\epsilon B/2}$. To keep the maximum smaller requires at least a fixed fraction of the $B/\Delta$ moves at these high counts, as the average scaled count reaches at least $B-\Delta$ and each overshoot is at most two. The first maximizing time is at least $c_0B$ by the lower bound $H_n\ge c_1e^{-c_2x}$ from the mean. At that time all but $o_{\PP}(1)$ of the logits are positive for fixed large $B$ by the square estimate. The geometric sequence of records in \app{ap:terminal} then keeps all but $O(e^{-c'B})+o_{\PP}(1)$ of the logits positive forever after $B$, apart from exceptional probability $O(e^{-c'B})$. The argument uses the same gaps with $dT_j$ replaced by $B\lambda_{\rm rec}^j$ and the same geometric sum. This proves $L_P\to0$.

Choose $1<\beta<2s$. With probability tending to one as first $P\to\infty$ and then $B\to\infty$, a fixed positive fraction of prompts have $z_i\ge0$ and $d u_i\le\beta x$ at every $x\ge B$, by the preceding result on the paths and the mean. Thus on that event
\begin{equation}\label{eq:uniform-ratio}
 h(-sx)/H_n\le C e^{-(2s-A\beta)x},\qquad x\ge B.
\end{equation}
In particular the contribution to $B_{P,d}$ for $x\ge U=C_{\rm cut}\log(1/d)$ is $o_{\PP}(d)$ for sufficiently large fixed $C_{\rm cut}$. Bound it on this event by the sum with the deterministic exponential majorant, apply Markov's inequality without conditioning the $R_n$, then release $B$.

For the all-success assertion when $d\log P\to0$, work first up to $x=1$. Each $D_i$ has martingale jumps bounded by $2d$ with summed conditional variances at most $C d$ since $r_i$ are bounded there. The exponential martingale bound for bounded differences with predictable variance gives probability at most $2e^{-c_\delta/d}$ of exceeding a fixed $\delta>0$ in absolute martingale displacement. This follows also by bounding the conditional log moment generating function by a constant times the variance times the squared argument for arguments of size at most $1/(2d)$. The drift per unit $x$ is bounded by $C\max_i |D_i|$. A union bound and Gronwall therefore put all logits above $(1-s)/2$ at $x$ nearest one with probability tending to one. Until the first nonpositive logit thereafter, $h$ is decreasing over all logits. For small fixed $\xi>0$, the sum $\sum_i e^{-\xi z_i/d}$ has conditional expected multiplier at most
\[
 e^{\xi s/P}\left(1-(1-e^{-\xi A})/P\right)\le1
\]
by ordering the rates and exponentials together. Its starting value is at most $P e^{-\xi(1-s)/(2d)}=o(1)$. Stopping excludes any such crossing with high probability, which proves the claim by Theorem~\ref{th:classify}.

\subsection{The variance correction}
For the remaining assertions $\liminf d\log P>0$. We prove
\begin{equation}\label{eq:clock-correction}
 B_{P,d}=I+d C_*+o_{\PP}(d).
\end{equation}
We include details since even a small constant error after division by $d$ changes the probability of complete coverage. Up to $U=C_{\rm cut}\log(1/d)$, for every fixed positive integer $p$,
\begin{equation}\label{eq:highmoment}
 \sup_{x\le U} M_p(x)\le d^{p-1/8}\quad\text{with probability tending to one},
 \qquad M_p=\overline{D_i^{2p}}.
\end{equation}
To verify this, stop at $M_1>1$. For a uniform choice instead of the actual choice the conditional change of $M_p$ divided by $\Delta$ is at most $C_p(d M_{p-1}+d^{2p-1})$, $M_0=1$, by the binomial expansion with vanishing first-order term. The difference for the actual choice is the empirical covariance of $r_i$ with the increasing function
\[
 b_p(D_i)=\big[(D_i+d-\Delta)^{2p}-(D_i-\Delta)^{2p}\big]/d.
\]
For $x\le1$ the covariance is bounded above by $C_p(M_p+d^{2p})$ by Lipschitz continuity of the rate and the polynomial difference bound, using the pairwise formula for covariance.

For $x\ge1$ a positive pair contribution requires $D_i<D_j$, $z_i<0$ and $r_i<r_j$. In particular $|D_i|\ge c_s x$. The difference of the $b_p$ is at most $C_p(|D_i|^{2p-1}+(D_j)_+^{2p-1}+d^{2p-1})$. Sum against $r_j/P^2$. The first and last terms are bounded by $C_p M_p/x$ since $\overline r=1$. On $D_j>0$, $r_j\le C$ since $M_1\le1$ puts at least half the mass within two units of the mean and $|(\log h)'|\le1$. Indeed $h(z_j)\le h((A-s)x)$ for $D_j>0$ by monotonicity of $h$ on the positive axis, while $H_n\ge c\,h((A-s)x)$ from this central mass. For the middle term use $(D_j)_+^{2p-1}\le |D_i|^{2p-1}$ when $D_j\le|D_i|$, and $(D_j)_+^{2p-1}\le D_j^{2p}/(c_s x)$ otherwise. This again gives $C_p M_p/x$. Thus the conditional drift per unit $x$ is at most
\[
 C_p\left(M_p/(1+x)+d M_{p-1}+d^{2p-1}\right).
\]
The bound also applies to expectations for the stopped process. Discrete Gronwall and induction give $\EE M_p(x)\le C'_p d^p(1+x)^{C'_p}$ up to the stop, including the stopping step. Stop additionally on first exceeding the threshold in \eqref{eq:highmoment} and use the same argument. Markov's inequality there, and for the original stop separately with $p=1$, prove \eqref{eq:highmoment}.

On $[0,U]$, $H_n\ge c_1e^{-c_2 U}$, a polynomial lower bound in $d$. Use \eqref{eq:highmoment} for $p=1,2$ and one sufficiently large fixed $p$ depending on $C_{\rm cut}$. On $|D_i|\le1$, Taylor expansion of $h$ at $y$ has relative remainder bounded by a constant times $(|D_i|+U/P)^3$ since the first three derivatives divided by $h$ are bounded and $h$ has bounded log derivative. The average of $|D_i|^3$ is at most $\sqrt{M_1M_2}\le d^{11/8}$. On the complement $h(z_i)/h(y)\le C e^{(1-s)U}=C d^{-(1-s)C_{\rm cut}}$, and every lower moment there is at most $M_p$. Thus even multiplication of its mass and its first three absolute moments by any prescribed fixed power of $1/d$ is harmless by choosing the last $p$ large enough. Since $1/P$ is smaller than any power of $d$, uniformly up to $U$ with high probability,
\begin{align*}
 H_n/h(y)&=1+\frac{h''(y)}{2h(y)}M_1+O(d^{5/4}),\\
 \overline{D_i r_i}&=(\log h)'(y) M_1+O(d^{5/4}).
\end{align*}
The martingale increment of $M_1$ is $2\Delta(D_{\iota}-\overline{D_i r_i})$ at selected index $\iota$. Until $M_1>1$ its conditional second moment is bounded by $C\Delta^2 e^{c_2 U}$ by the denominator bound. The maximal inequality on $U/\Delta$ steps gives accumulated noise smaller in probability than any fixed power of $d$. The drift formula now yields
\[
 \sup_{x\le U}|M_1(x)-d V(x)|=o_{\PP}(d).
\]
Indeed the local error per unit time is $O(d^{5/4})$ plus an exponentially small discretization error, and the homogeneous comparison factors $1+2\Delta(\log h)'(y)$ lie in $[0,1]$. Summation by parts bounds the filtered noise by twice its maximum absolute partial sum.

Finally the $R_n-1$ part of the sum defining $B_{P,d}$ through $U$ has variance at most $C U\Delta e^{2c_2 U}$. Use the first expansion, the approximation to $M_1$ and Riemann sums. The integral of $F$ is finite, the mesh is exponentially small, and $C_{\rm cut}$ can be chosen so the discarded integral of $F$ is $o(d)$. Together with \eqref{eq:uniform-ratio} this proves \eqref{eq:clock-correction}.

\subsection{Counting exceedances}
With probability tending to one the number $P Z_P$ lies between the numbers of initial requirements above $I/d+C_*\pm\delta$ for each fixed $\delta>0$. These two counts individually have binomial laws with probabilities $e^{-I/d-C_*\mp\delta}$. Take limits and then let $\delta$ decrease to zero to obtain the Poisson, zero and divergent limits claimed. Independence of the threshold from the clocks is unnecessary.

\subsection{A lower bound on losses from all clock requirements}\label{ap:lossbound}
Requiring just $d E_{i,0}> I-1+2\epsilon$ and using concentration of the remaining terms in \eqref{eq:lower-clock} about one would give the weaker exponent $I-1$. We improve it by allowing the cost to be distributed across many rings. For one prompt put $W=d\sum_{j\ge0}e^{-dAj}E_{i,j}$. For fixed $0<t<1$,
\[
 \Lambda_d(t)=d\log\EE e^{tW/d}
 =-d\sum_{j\ge0}\log(1-te^{-dAj})\ \longrightarrow\
 -\int_0^\infty\log(1-te^{-x})\,dx=\Lambda(t).
\]
The same Riemann sum argument applies to the first two derivatives by exponential decay locally uniformly in $t$, and $A\to1$. For $v>1$, choose $t_v$ with $\Lambda'(t_v)=v$. Under the probability measure with density $\exp((t_v W-\Lambda_d(t_v))/d)$ the mean tends to $v$ and the variance is $d\Lambda_d''(t_v)=O(d)$. Hence for $\epsilon>0$ and $v=I+2\epsilon$,
\[
 \PP(W>I+\epsilon)\ \ge\
 (1-o(1))\exp\{(\Lambda_d(t_v)-t_v(v+\epsilon))/d\}
\]
by restricting to $|W-v|<\epsilon$ and undoing the change of measure. The limiting exponent in the numerator tends to $-J_{\rm clk}$ as $\epsilon\downarrow0$. The tests are independent across prompts. For $d\log P\to \kappa\in(J_{\rm clk},I]$ and $b<\kappa-J_{\rm clk}$, choose $\epsilon$ so their expected count exceeds $e^{b'/d}$ for some $b'>\max(b,0)$. By binomial concentration and \eqref{eq:clock-correction}, with probability tending to one at least half that many pass and $B_{P,d}<I+\epsilon$. Each passing prompt is lost by \eqref{eq:lower-clock}. Subtracting a tight number of zero-update prompts in the Poisson window leaves the claimed bound. This calculation optimizes a sufficient test for loss only.

\subsection{A uniform lower bound on the number of updates}\label{ap:minimum}
Let $B(T)$ truncate $B_{P,d}$ to the first $\lceil TP/d\rceil$ events. The same compact-interval argument gives $B(T)\to I_T=\int_0^T F(x)\,dx$ in probability for $d\log P\to \kappa\in(J_{\rm clk},I)$. For $x,v\ge0$,
\[
 \frac{h(-sx+v)}{h(-sx)}
 \ge \frac{h(v)}{h(0)}=\frac1{\cosh^2(v/2)}
\]
by concavity of $\log h$. If prompt $i$ has fewer than $m=\lceil\rho_0/d\rceil$ rings by then, it spent this entire interval at counts $j<m$. Its scaled internal time is therefore at least $B(T)/\cosh^2(A\rho_0/2)$, yet at most $d\sum_{j=0}^{m-1}E_{i,j}$. For any $\rho_0<q_0<I_T/\cosh^2(\rho_0/2)$ the former bound exceeds $q_0$ with high probability simultaneously for all such prompts. The exponential moment at $1-\rho_0/q_0$ gives
\[
 \PP\left(d\sum_{j=0}^{m-1}E_{i,j}\ge q_0\right)
 \le \exp\{-(q_0-\rho_0-\rho_0\log(q_0/\rho_0)+o(1))/d\}.
\]
Choose $I_T>q_0>\kappa$ and then $\rho_0$ small enough that the exponent cost exceeds $\kappa$ and the preceding constraint on $q_0$ holds. A union bound over $P$ prompts proves \eqref{eq:manyupdates}. No rate of convergence for the common threshold is required in this union bound.

For the example, $2.2451<I<2.2452$ and $J_{\rm clk}<0.73$. For $x\ge5$ we have $h(-sx)\le2e^{-sx}$ and $h(y)\ge2e^{-y}/(1+e^{-1/2})^2$ since $y\ge1/2$, so $F(x)\le(1+e^{-1/2})^2e^{-(2s-1)x}$ and $I-I_5\le(1+e^{-1/2})^2e^{-4}/0.8<0.0591$. Hence $I_5/\cosh^2(0.2)>2.186/1.0406>2.10$. Thus $\rho_0=0.4$ and $q_0=2.10$ work, with cost above $1.03$. To check $J_{\rm clk}$, use the tangent lower bound for $\Lambda$ at $0.85$, retaining the first 40 positive terms for its value and the exact derivative. Maximizing the resulting affine upper bound over $[0,1]$ suffices.\qed

\section{Silence and recovery in a pair of prompts}\label{sec:pair}
\subsection{A test using only the other prompt}
Whether a prompt can stop receiving updates is decided, away from ties, by evaluating its own features at the minimum-norm vector of the other prompt. Return to arbitrary prefix features and one target per prompt. Write $h_i(w)$ for the probability a group on $i$ is active. By \eqref{eq:bin} and Lemma~\ref{lem:drift}, $h_i\asymp e^{-S_i}$. Define \emph{silence} for a prompt as receiving only finitely many active groups. Silence need not mean that the prompt is lost.

\begin{proposition}[Silence test]\label{prop:two}
With just two prompts, label the one of interest $b$ and the other $g$. Compute the unit-margin minimum norm vector $v_{\{g\}}$ on $g$ alone. Set
\begin{equation}\label{eq:diagnosis}
 \alpha_b=\ell D_b(v_{\{g\}})/k+(m_b(v_{\{g\}}))_+ .
\end{equation}
If $\alpha_b\ne1$, the following are equivalent from any finite start.
\begin{enumerate}
\item Prompt $b$ has positive probability of being silent.
\item Prompt $b$ has positive probability of receiving no active group ever.
\item $\alpha_b>1$.
\end{enumerate}
On silence, $w_t/\log t\to v_{\{g\}}/k$ and $h_b(w_t)=t^{-\alpha_b+o(1)}$ almost surely. A positive deficit in \eqref{eq:diagnosis} gives loss of $b$, whereas a positive minimum gives success by transfer.
\end{proposition}
\begin{proof}
One prompt always solves. On a failure path Lemma~\ref{lem:records} would imply $(m_g)_+=o(A_t)$. The second inequality of \eqref{eq:compare} and the within-prompt bound \eqref{eq:softmin} then give $\ip{w_t}{\Ect\Delta w_t}\le a_t(o(A_t)+C)$. Expanding the square with Lemma~\ref{lem:clock} yields $\norm{w_t}^2=o(A_t^2)$, impossible.

Now ignore all updates on $b$, retaining the iid prompt schedule. The restricted process solves $g$ and has the stated log direction since the number of $g$ attempts up to $t$ is asymptotic to $\nu_g t$. Conditional on that schedule and the randomness on $g$, the probability of no active group on $b$ is the product over $b$ attempts of $1-h_b(w_t)$ along this restricted path. This follows first for finite prefixes by independence, then by continuity of probability. Every factor is positive. As $h_b(w_t)=t^{-\alpha_b+o(1)}$ and $b$ attempts have positive density, the product is positive for $\alpha_b>1$ and zero for $\alpha_b<1$. The same conditional argument after each finite prefix proves the claims about silence, including the almost-sure limits.
\end{proof}

\subsection{At equality a second scale can decide}
Here is an explicit example in which both values of the silence test occur at exactly $\alpha_b=1$. Let $u,e,f$ be orthonormal and use two independent binary positions per prompt. The two differences for $g$ are $a u$ and $a u+B e$, with $a=B=1/2$. Prompt $b$ repeats the difference
\[
 x_b=-\tfrac a2u-C e+\sqrt{1-a^2/4-C^2}\,f,\qquad 0<C<3/4 .
\]
All intercepts are zero. There is a common positive direction by taking $u$ plus a sufficiently large multiple of $f$. Take $M=2$ with any $d=\eta c_1>0$. Since $v_{\{g\}}=u/a$, the first-order test is tied regardless of $C$.

\begin{proposition}\label{prop:second}
Silence of $b$ has positive probability if and only if $2C>B$.
\end{proposition}
\begin{proof}
Generate a path consisting solely of successive active $g$ groups with their correct conditional distribution. In event time, the probability of continuing this path at each step, averaged over which prompt is chosen next, is
\[
 (1+\nu_b h_b/(\nu_g h_g))^{-1}.
\]
The probability of never choosing $b$ is the expectation of the infinite product. Along the forced path let $j$ count failed responses with a second-position error, also counting errors in both positions. A $g$ update adds $d$ times the sum of the differences at the mistaken positions. Thus $\ip e w=\ip e{w_0}+d B j$ and $z_1=a\ip u w$ grows at least linearly in the event count. The second logit is $z_1+d B^2 j+O(1)$. At each event the conditional probability of increasing $j$ lies between fixed positive multiples of $\exp(-d B^2j)$. This is the second-token error probability divided by the probability of any error. Each level is left almost surely and the expected number of visits at level $j$ is at most $C_0\exp(dB^2 j)$.

Meanwhile $h_g\asymp e^{-z_1}$ and $h_b/h_g\asymp\exp(-2d B C j)$. If $2C>B$, the sum of these ratios has finite expectation by the visit bound, giving a strictly positive product almost surely. If $2C\le B$, the ratios dominate a fixed multiple of the conditional probability of increasing $j$. The latter probabilities have infinite sum almost surely by conditional Borel--Cantelli, since $j$ increases infinitely often. Apply the same reasoning after any finite prefix.
\end{proof}
The redundant tight token of $g$ explains the tie. It moves the parameter in a second direction only about logarithmically in the number of active groups. The first-order direction misses this effect.

\subsection{A symmetric pair has an exact condition for loss}
Let two unit vectors $x_1,x_2$ have $\ip{x_1}{x_2}=-c$, $0<c<1$. Take uniform prompts, each requiring $N$ independent ones with common logit $\ip{x_i}w$ and no intercept. The normalized margin is $\sqrt{(1-c)/2}$. From zero initialization, write $w=U x_1+V x_2$. The logits are $z_1=U-cV$ and $z_2=V-cU$. In event time $U,V$ are nondecreasing with one increasing at each step.
\begin{corollary}\label{cor:pair}
From zero, the exact mean iteration solves both prompts. For \eqref{eq:group} one prompt is permanently lost with positive probability exactly when
\begin{equation}\label{eq:pair}
 N\ell c>k .
\end{equation}
Almost surely either both prompts succeed or one receives only finitely many active groups and tends to fail while the other succeeds. Both-success has positive probability in all cases.
\end{corollary}
\begin{proof}
Symmetry makes the mean iteration increase both logits equally. A finite limit is impossible by positivity of the drift at finite parameters. For $N\ell\ge k$ use Theorem~\ref{th:classify}. On a singleton $G=\{i\}$, $v_G=x_i$ and the relative interior assumption is automatic.

For $N\ell<k$ a direct argument suffices. The logit sum $(1-c)(U+V)$ grows linearly in the number of events. In any fixed bounded strip for $z_2$, the probability of a move on prompt 1 is eventually exponentially small in that index, hence summable. All moves on prompt 2 increase its logit by at least $d_0$, the positive lower bound on jump sizes in \app{sec:classify}. Taking countably many strips wider than the largest jump shows $z_2\to+\infty$ or $z_2\to-\infty$. Indeed after the last opposing move in a strip one must leave upwards if it is revisited, and cannot cross back through its interior. The same holds for $z_1$. If $z_2\to-\infty$, then $z_1\to+\infty$ and
\[
 \frac{\pi_2^*}{\pi_1^*}\asymp
 \exp(kz_1+N\ell z_2)
 =\exp\!\left((k-N\ell c)z_1+N\ell(1-c^2)V\right)
 \longrightarrow\infty.
\]
The martingale strong law would force the fraction of moves on prompt 2 to tend to one, contradicting the negative limit. Symmetry excludes loss of prompt 1. Finally Theorem~\ref{th:subset} with both prompts retained gives positive probability of complete success.
\end{proof}

\para{A budget reversal}
For $N=2$, $c=3/4$ and all mixed counts active, a loss path takes $\pass{1}$ from $1/4$ to $1/2$ but $\pass{256}$ from $1-(3/4)^{256}$ to $1/2$. The high-budget direction is already reversed at $K=3$. All claims use the same path and true probabilities. The comparison is between initialization and the limit, with no assertion of monotonicity at intermediate times.

\subsection{Small weights and rare losses}\label{sec:epsilon}
The smallest success and failure counts with positive weight determine the universal guarantee. The sizes of the weights strongly affect how often a failure is seen.

Take $M=3$ and $c_1=1,c_2=\varepsilon$. Fix $1<s=Nc<2$, $d=s-1$ and $p=2-s$, and let $\eta>0$ be fixed. Write $P_\varepsilon$ for the probability of permanently losing either prompt, and $P_\varepsilon^{(0)}$ for the probability that only one prompt ever receives an active group.
\begin{theorem}\label{th:rare}
Both probabilities vanish at $\varepsilon=0$. For every $\varepsilon>0$ both are positive. With $L=\log(1/\varepsilon)$, each of $P=P_\varepsilon$ and $P=P_\varepsilon^{(0)}$ satisfies
\begin{equation}\label{eq:logquad}
 -\log P=\frac{2-s}{2\eta(s-1)^2}(L-\log L)^2+O(L)
 \qquad(\varepsilon\downarrow0).
\end{equation}
\end{theorem}
In particular the probability is smaller than every fixed positive power of $\varepsilon$ for sufficiently small $\varepsilon$. The estimate covers paths with any number of early switches. Replacing the loss event by uninterrupted success on the first prompt would give only the lower bound on its probability.

\begin{proof}
At zero use Corollary~\ref{cor:pair}. At positive weight, on a path updating only prompt 1, write $y=U$. The raw group rates of a prompt 1 event with $J=1$, a prompt 1 event with $J=2$, and a rival event of either type are comparable respectively to
\[
 e^{-2y},\qquad e^{-y},\qquad e^{-s y}.
\]
All comparisons are uniform over $y\ge0$ and positive $\varepsilon$ since positive weights affect the jump sizes only. Positive probability of no rival follows by summing the ratio to the second rate, since $y$ increases at least by $\eta\min(1,\varepsilon)$ per leader event.

Take $0<\varepsilon<1$ sufficiently small and
\[
 T=(L-\log L-C_{\rm pair})/d
\]
with a large fixed constant $C_{\rm pair}>0$ chosen below. To reach $T$ without a rival, split the interval into levels $m\eta$ up to $\lceil T/\eta\rceil\eta$. From level $m\eta$ or above, the conditional probability of reaching the next level before a rival is at least $c_0 e^{-p(m+1)\eta}$, with $c_0\le1$. Indeed, while still in this interval, a $J=1$ leader jumps at least $\eta$ and, conditional on a $J=1$ leader or a rival, the former has at least this probability. Intermediate $J=2$ leader events only advance the state. If the level has been skipped the success probability is one. Multiplying these bounds costs at most $pT^2/(2\eta)+O(T)$ in negative log probability. From $T$ onward the cost of only leader events is at most
\[
 C\sum_{j\ge0} e^{-d(T+j\eta\varepsilon)}
 \le C' e^{-dT}/\varepsilon=O(L).
\]
This uses $\log(1+x)\le x$ on the rival-to-leader odds. It proves the required lower probability bound for both events.

\para{An upper bound allowing returns}
For loss of prompt 2, set $v=-z_2/c=U-V/c$. Then $z_1=v+(1/c-c)V\ge v$. For $v_0\le v<T$ use
\[
 F(v)=\exp(\beta v^2-Bv),\qquad \beta=p/(2\eta).
\]
We verify that $F$ has nonpositive conditional drift there. First choose $B$ large, then $v_0$ sufficiently large so $F$ is increasing over the range including possible downward overshoots. All rival moves decrease $v$. A rival event with $J=1$ occurs with probability at least $a_0 e^{-sv}$, and decreases $v$ by at least $\eta/c$, reducing $F$ by a fixed fraction, say half.

For a leader event with $J=1$, let $l$ be the total number of mistakes beyond the two mandatory errors among failed responses. Its probability is at most $C e^{-(2+l)v}$ and it increases $v$ by $a_l=\eta(1+l/2)$. After dividing the positive drift by $e^{-s v}F(v)$ its contribution is at most
\[
 C\exp\big\{[-p-l+p(1+l/2)]v+\beta a_l^2-Ba_l\big\}
 =C\exp\{-slv/2+\beta a_l^2-Ba_l\}.
\]
There are only finitely many $l$. Choose $B$ large enough to make their sum below $a_0/4$. For $J=2$, the leader probability is at most $C e^{-v}$ and the increment at most $\eta N\varepsilon$. On this interval the relative increase in $F$ is at most $C\varepsilon v$, since $\varepsilon T\to0$. Thus the contribution in the same units is at most $C\varepsilon v e^{dv}\le C' e^{-C_{\rm pair}}$. Choose $C_{\rm pair}$ to make this at most $a_0/4$ as well. This proves the drift assertion.

A crossing into $[v_0,\infty)$ has overshoot at most $\eta N$. For large $T$, stopping the nonnegative supermartingale on the next downcrossing or hit of $T$ bounds the probability of hitting $T$ on that excursion by $C/F(T)$. This bound follows by truncation even if the exit time can be infinite. In event time the expected number of upcrossings is $O(1/\varepsilon)$. Just before one, $v\in[v_0-\eta N,v_0]$, so the rival activation probability is bounded below in raw time, and the conditional leader probability in event time is at most $C\exp[-(1/c-c)V]$. But $V=(U+V-v)/(1+1/c)$ and $U+V\ge n\eta\varepsilon$ after $n$ events. Sum the geometric bound over $n$. A union bound and symmetry now give $P_\varepsilon\le C/(\varepsilon F(T))$. Combining both bounds yields \eqref{eq:logquad}.
\end{proof}

\section{Experiments and numerical error controls}\label{ap:tests}

A \emph{registered} prediction is one written in a local record before the corresponding runs, without external registration. Event-time simulations skip inactive groups by drawing the geometric waiting time using the current total probability of activity. This changes computational cost while preserving the sampling law in ideal arithmetic. Simulations give finite evidence. They do not establish limits, growth rates or uniform error bounds. Theorems, and the specific deterministic probability enclosures identified below, have separate proofs.

\subsection{Many small conflicts produce the predicted losses}\label{sec:emp-pop}
Averaged over 128 systems of $4096$ prompts, the fraction lost is within $0.000760$ of the count equations in all seven configurations. We compared \eqref{eq:fluid} to new training runs with $P=4096$ and \emph{one} token per prompt. No parameters were fit. Each prompt is correct with probability $1/2$ at initialization. For $s=0.9$ the off-diagonal inner product is $-0.0002197265625$ and the smallest Gram eigenvalue exceeds $0.1$. For $M=2$ we use all mixed groups. For $M=3$ the last row uses exactly two successes.
\begin{table}[!htbp]
\centering
\caption{\textbf{Predictions for permanent losses.} $L$ includes every lost prompt, $Z$ only those never receiving an active group. Equations give numerical approximations to large-$P$ limits. Runs are means of 128 finite systems. SE is the standard error of the mean $L$ across systems.}\label{tab:population}
\begin{tabular}{rrr rrr rr}
\toprule
$s$ & $d$ & $M$ & $L$ (Eq.) & $L$ (runs) & SE & $Z$ (Eq.) & $Z$ (runs)\\
\midrule
$0.90$ & $0.5$ &2&0.12411&0.12367&0.00022&0.00575&0.00573\\
       & $1$   &2&0.17904&0.17868&0.00025&0.05607&0.05602\\
       & $2$   &2&0.24367&0.24378&0.00023&0.17828&0.17814\\
       & $4$   &2&0.32361&0.32320&0.00024&0.31654&0.31616\\
$0.68$ & $1$   &2&0.03216&0.03215&0.00016&0.01308&0.01305\\
       & $2$   &2&0.08941&0.08887&0.00023&0.07296&0.07253\\
$2/3$  & $1$   &3&0.21309&0.21233&0.00027&0.14684&0.14631\\
\bottomrule
\end{tabular}
\end{table}

All 896 trajectories reached a state with a conditional upper bound below $6.1\times10^{-11}$ on \emph{any} future change invalidating their classification, assuming ideal arithmetic and sampling. This bound controls the stopping decision only. The largest discrepancy across the seven configurations was $0.000760$ for $L$ and $0.000531$ for $Z$, rounding up. The equations describe the limit of large $P$ and the runs have $P=4096$. Six of the seven run averages of $L$ lie below the equation value. The difference is about two standard errors in the first row and more than two in the last two rows. Appendix~\ref{sec:endings} gives the stopping inequality and numerical limitations.

At the smallest jump size in the table, almost all losses are late losses. In the first row around $95\%$ of lost prompts had received an active group. A large jump instead pushes prompts down before they produce their first active group. In the fourth row nearly all losses came from prompts that never had an active group. Each prompt in both settings is still drawn infinitely often almost surely.

\para{Two independent checks at fixed horizons}
First, we simulated the exact active-choice distribution aggregated by equal counts. Over eight configurations and 256 independent systems per configuration, the maximum absolute errors in the fractions with zero, one and two updates at the registered event checkpoints were $0.000603$, $0.000954$ and $0.000808$ respectively. The eighth setting uses $s=2/3$, $M=3$, $d=1$ and a single success. Here all prompts eventually recover by Theorem~\ref{th:fluid} and its finite-$P$ argument.

Second, we sampled every prompt and answer for 96 fresh systems per configuration at budgets of $4,16,64,256$ raw groups per prompt. The largest errors in mean zero-event rate, $\pass{1}$ and $\pass{256}$ were $0.001321$, $0.000647$ and $0.000667$. At the last budget every prompt had been sampled in every run. In the first row of Table~\ref{tab:population}, $\pass{1}$ rose from $0.5$ to $0.85636$, while $\pass{256}$ fell from $1-2^{-256}$ to $0.87694$. Figure~\ref{fig:population} shows their evolution. For the three-response comparison at $s=2/3$, $\pass{256}$ was $0.86450$ using a single failure and $0.99999$ using a single success. All of these measurements evaluate the training prompts using their exact probabilities at each checkpoint.

\para{A structural test without equal pairwise effects}
We kept the predictions for $s=0.68$ and changed to the four-block structure of Corollary~\ref{cor:regular}. One quarter of the interactions are now helpful up to the diagonal correction. With $d=1$ the predicted loss was $0.032160$ and the measured fraction was $0.032288$ (SE $0.000201$). With $d=2$ the corresponding pair was $0.089414$ and $0.089483$ (SE $0.000263$). There were 96 fresh runs at each setting. The largest error for the fraction never updated was $0.000084$. Every trajectory met the separate conditional stopping criterion of Appendix~\ref{sec:endings} with an upper bound below $9\times10^{-9}$. The end of Section~\ref{sec:regular} gives a counterexample to replacing the row condition by a global mean.

\para{Full coverage did not give full success}
Of the 1,479 runs below in which every prompt was updated, none solved every prompt. Theorem~\ref{th:small} predicts how often full coverage occurs, with no fitted parameters. At $s=0.9$ we computed $I=2.2451114$ and $C_*=0.6465698$ from \eqref{eq:smallconstant}. Set $d=I/(\log(P/\mu)-C_*)$. The predicted probability that every prompt receives at least one update is $e^{-\mu}$. Dropping the variance term at the same step size would give $\exp(-\mu e^{C_*})$. The last two columns below are conditional on every prompt receiving an update.
\begin{center}
\small
\begin{tabular}{rrr rrr rr}
\toprule
$P$&$\mu$&$d$&No correction&Corrected&All updated&Mean lost&Min lost\\
\midrule
2048&0.5&0.29267&0.3850&0.6065&655/1024&175.55&148\\
2048&1&0.32174&0.1482&0.3679&409/1024&188.11&165\\
2048&2&0.35722&0.0220&0.1353&155/1024&203.48&188\\
8192&1&0.26841&0.1482&0.3679&260/640&657.64&620\\
\bottomrule
\end{tabular}
\end{center}
All 3,712 paths met the stopping criterion of Appendix~\ref{sec:endings}, with remaining conditional error less than $4.1\times10^{-11}$ per path under ideal sampling and arithmetic. All four observed coverage frequencies exceed the corrected limit. Its worst absolute discrepancy over the frequencies for zero, one and two missing prompts was $0.03838$, rounded up. The correction substantially helps, but the finite-size errors are visible.

\para{A finite-step follow-up}
The direction of the discrepancy suggested replacing the asymptotic mean $\mu$ by $P Z(d)$ using the numerical count equations at the actual step. This is a heuristic for finite systems. It improved all four coverage predictions above retrospectively. To test it separately we fixed three new settings, $P=1024$, $\mu=1$, and $s=0.75,0.82,0.95$, with steps given by the same formula. Predictions for full coverage using $\exp(-P Z(d))$ were $0.42315,0.40446,0.36359$. In 1,536 new runs each we observed $637,618,564$ full coverages, frequencies $0.41471,0.40234,0.36719$. The sum of absolute errors fell from $0.08199$ with the limiting $1/e$ to $0.01415$. The third comparison alone slightly favors $1/e$ and is below the resolution of this experiment.

\para{The finite-step correction persists at accessible sizes}
We integrated the count equations at $s=0.9$ for smaller steps. The quantity $-\log Z(d)-I/d$, whose limit is $C_*=0.6466$, equals $0.677$ at $d=0.40$, rises to about $0.689$ near $d=0.2$, and only then decreases. At $\mu=1$ the latter step corresponds to $P$ near $10^5$. Thus at accessible sizes the coverage frequency should follow $\exp(-PZ(d))$ and stay above $e^{-\mu}$. We registered this prediction and tested it with a direct simulation that tracks every prompt. For $P=512,2048,8192,32768$ and $\mu=1$ the predictions were $0.3790,0.3813,0.3826,0.3833$. In 40,000 runs each we observed $0.3821,0.3827,0.3801,0.3874$ (SE $0.0024$). All four are closer to the finite-step value than to $e^{-1}=0.3679$.

\para{Even the least updated prompt is updated repeatedly}
We next tested the explicit example following \eqref{eq:manyupdates}, with $s=0.9$ and $d=1/\log P$. At the common checkpoint of $\lceil5P\log P\rceil$ active groups we recorded the smallest count. We continued \emph{the same paths} to the stopping criterion of Appendix~\ref{sec:endings}. For $P=256,1024,4096$ the two bounds in the example held jointly in $63/64$, $48/48$ and $16/16$ runs. The sole exception had two updates on its least updated prompt, below the required three, and lost 13 prompts. At $P=4096$ every prompt in every run had been updated at least six times, yet each run lost at least 116 prompts. The two theoretical lower bounds rounded up here are four and ten. The largest remaining conditional error bound was below $4\times10^{-11}$ per run. These small samples check the direction and the common-path requirement. They do not determine the optimal exponent.

\subsection{A stopping inequality for the large population}\label{sec:endings}
For the checks of Theorem~\ref{th:fluid} the only active count is $j=\ell$ with $k=M-j$. At event $n$, let $G$ denote the prompts with positive logits, require no zero logit, and put $m_G=|G|>0$, $A=1+s/P$, $t=n/P$. Write $\bar u$ for their mean count and $r_-$ for the largest count outside $G$. Set
\[
 D=\bar u-st/A,\qquad
 a=kd(A/m_G-s/P),\qquad b=\ell ds/P-a .
\]
Require the count range within $G$ to be less than $D$, and $a,b>0$ if an outside prompt exists. Consider two stopping events. The first is an outside choice. The second is reaching range at least the corresponding $D$ within $G$. Before either event, $\bar u$ increases by $1/m_G$ per event, the minimum inside logit is positive and all outside logits remain negative.

A range violation requires choosing an inside prompt with count at least $D-1$ above the inside minimum just before the move, with $D$ evaluated then. Its activity rate divided by that of a minimum-count inside prompt is at most $2^M e^{-kdA(D-1)}$. An outside rate relative to that same denominator is at most $2^M\exp\{\ell d(A r_- -st)+kdAD\}$. The two bounds decrease by factors $e^{-a}$ and $e^{-b}$ per event. Summing up to any first violation, the conditional probability of either stopping event is at most
\[
 2^M\left[m_G e^{-kdA(D-1)}(1+1/a)+
 (P-m_G)e^{\ell d(A r_--st)+kdAD}(1+1/b)\right].
\]
Omit the second term if $m_G=P$. Without either violation the negative logits tend to $-\infty$, and all inside logits are positive. Sign stabilization and divergence in Theorem~\ref{th:classify} give the classification up to a null event. Every never-active prompt is outside $G$.

We checked both terms every $8P$ events and required each below $4\times10^{-11}$. The number of events divided by $P$ at stopping ranged from 40 to 392. The empirical unit is one entire system. We do not compute standard errors as if different prompts in one run were independent.

The numerical solution of \eqref{eq:fluid} uses an absorbing last bin and an implicit Radau solver. Predictions for the terminal test use bins 0 to 145 and a finite time from 14 to 72, depending on the configuration. We compare finite-horizon predictions against a second solver and bin cutoff. These are numerical approximations with no validated global discretization error or uniform terminal time error. The raw-budget predictions solve the time-changed system directly.

\para{A different stopping bound for the signed four-block test}
Use the four groups of Corollary~\ref{cor:regular}, and set $b=0.94$, $\Delta=1.04$, $A=1-0.10/P$. With $n_i^*$ the total number of events in the block of prompt $i$, its logit divided by $d$ is
\[
 l_i=A u_i-b t+\Delta n_i^*/P .
\]
Freeze the current positive set $G$, with $m_G=|G|$, $g=m_G/P$ and $g_{\max}$ the largest fraction of $G$ in any one block. The mean of $l_i$ on $G$ is at most $ut$, $u=A/g-b+\Delta g_{\max}$. Put $\theta=(u+b)/A+0.09$. Require all counts below $\theta t$ at the start, and define
\[
 r_1=d(A\theta-b-u),\qquad r_2=d(b-\Delta\theta/4-u).
\]
Both must be positive.

First force all choices within $G$ with their relative activity probabilities. While all are positive these probabilities decrease with $l_i$ for two responses. For $\xi>0$, the conditional mean of $e^{-\xi l_I}$ at a chosen prompt $I$ is at least the uniform average over $G$ by the rearrangement inequality. All $l_i$ decrease by at most $b/P$ except for the chosen one, which gains one. Thus $S=\sum_{i\in G}e^{-\xi l_i}$ has conditional expected multiplier at most
\[
 e^{\xi b/P}\left[1-\frac{1-e^{-\xi(1+b/P)}}{m_G}\right].
\]
Check this is at most one with $\xi=1.7(1-bg)$. The chance of reaching a nonpositive inside logit is at most the initial $S$ by stopping.

Before either a sign violation or a count exceeding $\theta t$, an imminent count violation needs a choice with $u_i\ge\theta t-1$. Comparing its odds to a minimum inside logit bounds the total chance by $4m_G e^{dA-r_1t}(1+P/r_1)$ after summation. The count cap gives $n_i^*/P\le\theta t/4$. For a fixed outside count, $l_i$ therefore stays below $A r_--(b-\Delta\theta/4)t$, where $r_-$ is the maximum outside count. Comparing rates as before bounds the chance of any outside choice by $4(P-m_G)e^{d A r_--r_2t}(1+P/r_2)$. This uses the global upper bound $p(1-p)\le e^{d l_i}$ even if an outside logit temporarily turns positive. Coupling to the original process up to the first outside choice and summing the three bounds gives the stopping test. Without any violation every outside logit tends to $-\infty$. This check uses the terminal set, without an assumption of permanent sign stability on the outside from the checkpoint.

\subsection{Loss probabilities and waiting times for two prompts}\label{ap:weights}
In the three-response pair, the probability of loss falls from $0.7179271951$ to $2.0997860\times10^{-4}$ as the second weight falls from $1$ to $1/128$. It is zero at weight zero and positive at every positive weight. A positive second weight lowers the number of failures needed for an update from two to one. The leading prompt then stays active for longer and can keep the other one down.

For $N=2$, $c=3/4$, $M=3$, $\eta=1$ and weights $(1,\varepsilon)$, Table~\ref{tab:rare} gives the probabilities of Section~\ref{sec:epsilon}. The normalized margin is $1/\sqrt8$. Requiring exactly one success lowers the universal sufficient threshold from $1/2$ to $1/3$. At $\varepsilon=1$ even the infinite-time average over runs hides a bimodal outcome. The limiting $\pass{1}$ is one or $1/2$ and its expectation is $0.6410364\ldots$.

\begin{table}[tbp]
\centering
\caption{\textbf{Eventual probabilities for the symmetric pair.} Decimal values are rounded. For $1\le m\le128$ the full column is enclosed independently by the integer recursion in Appendix~\ref{sec:numerics}. The last two full entries use the folded integer recursion. Every reported one-prompt entry has an independent integer enclosure.}\label{tab:rare}
\begin{tabular}{rll}
\toprule
$m=1/\varepsilon$ & Loss of either prompt & Only one prompt ever active\\
\midrule
1     & $0.7179271951$ & $0.5457849135$\\
4     & $0.2756921754$ & $0.2110839726$\\
16    & $0.0465217264$ & $0.0359916115$\\
64    & $0.0020586145$ & $0.0015695998$\\
128   & $2.0997860\times10^{-4}$ & $1.5898011\times10^{-4}$\\
256   & $1.1849943\times10^{-5}$ & $8.9260502\times10^{-6}$\\
1024  & $4.9619425\times10^{-9}$ & $3.7164906\times10^{-9}$\\
65,536& --- & $2.1331549\times10^{-27}$\\
\bottomrule
\end{tabular}
\end{table}

For the full loss probability through $m=1024$ and the one-prompt probability through $m=65536$, the absolute residual of \eqref{eq:logquad} divided by $L=\log m$ stayed below $1.27$ over the registered large-$m$ points. Over the last doubling of $m$, the slopes of negative log probability against $\log m$ exceeded six and twelve respectively. A fixed power law would have a constant slope.

\para{Enumeration and raw sampling checks}
Each raw group in the three-response example has six sampled bits. For a simpler hand check, let $N=M=2$ with fair bits and standardized rewards. Of the 16 ordered groups, 10 are inactive, four give length $\eta/2$, and two give length $\eta$. The expected length is $\eta/4$. An independent rational enumeration checks the group-mean identity over 4,888 ordered groups on small trees, including reversed individual steps.

\begin{figure}[tbp]
 \centering
 \paperfigure{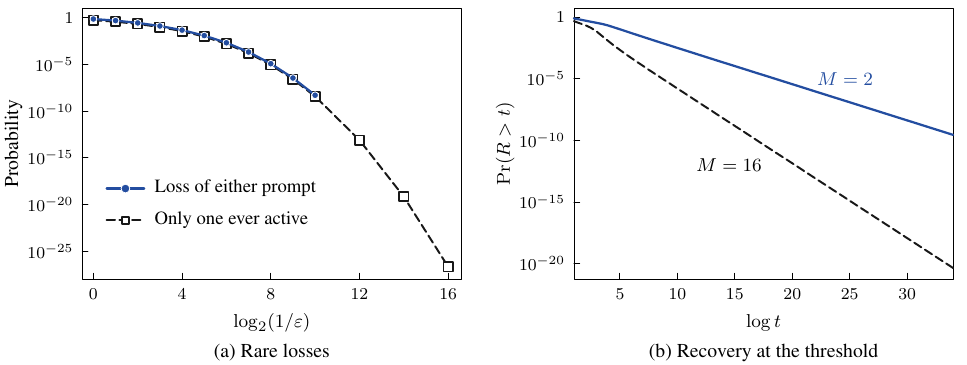}{.955\linewidth}
 \caption{(a) The two probabilities in Figure~\ref{fig:front} nearly coincide on a logarithmic scale. The calculation of $P_\varepsilon$ stops at $\varepsilon=2^{-10}$, while that of $P_\varepsilon^{(0)}$ extends to $2^{-16}$. (b) At the critical angle, $R$ counts groups until the initially disadvantaged prompt recovers its starting success probability. With $N=2$ and $\eta=1.2$, the mean recovery time is infinite for $M=2$ and finite for $M=16$ (\thm{th:wait}).}\label{fig:times}
\end{figure}

A separate forward recursion predicted the probability of only one active prompt so far at seven raw budgets from 32 to 131,072 groups and four weights including zero. Independent direct sampling drew all six bits at every round on 65,536 paths per configuration. Across 28 forecasts the maximum absolute deviation was $0.00347$, and the largest standardized deviation was $1.91$ binomial standard errors. At $\varepsilon=0$, 12 of 65,536 paths were still one-sided at the last checkpoint even though the limiting loss probability is zero. Figure~\ref{fig:times} compares the infinite-horizon probabilities and shows the recovery times studied next.

\newpage
\para{At the critical angle}
We integrated over the first rival event by simulating conditional leader paths, charging each possible switch its exact conditional probability, and simulating recovery after the switch. We used 64 independent blocks of 256 paths per configuration. Regressions over $18\le\log t\le34$ on a half-unit grid gave the following positive tail exponents.
\begin{center}
\begin{tabular}{rrrrrr}
\toprule
$N$&$M$&$\eta$&Predicted& First correction & Recovery\\
\midrule
2&2&1.2&0.67578&0.67580&0.67594\\
2&16&1.2&1.39588&1.39542&1.39572\\
3&4&1.7&0.39081&0.39071&0.39072\\
\bottomrule
\end{tabular}
\end{center}
The worst absolute error was $0.000452$. To make the oscillation detectable, a separate stress test used $N=M=2$ and $\eta=12$. Formula \eqref{eq:fourier} predicted $-0.032255+0.008612\,\mathrm i$. The first Fourier coefficient divided by the mean, averaged over periods 9 through 20 with 64 phase points, was $-0.032311+0.008773\,\mathrm i$. The complex error was $0.000170$. These unusually long horizons were reached by the conditional geometric construction.

\subsection{An enclosure for an infinite event}\label{sec:numerics}
Here $N=2$, $c=3/4$, $M=3$, $c_1=1$, $c_2=1/m$ and $\eta=1$, with $m$ a power of two. Put $D=\max(2,m)$, $h=1/D$. The coordinates $U,V$ lie on the grid with spacing $h$. At success probability $p=p_{\rm tok}^2$ with $p_{\rm tok}=\sigma(z)$ set $a=2p_{\rm tok}(1-p_{\rm tok}), b=(1-p_{\rm tok})^2$. Ignoring a common factor the five masses and step lengths for a prompt are
\[
 (pa^2,2pab,pb^2,p^2a,p^2b),\qquad
 (1,3/2,2,1/m,2/m).
\]
The masses sum to $p(1-p)$. Normalize across both prompts. The eventual probability satisfies the resulting backward averaging recursion. There are no cycles since $S=U+V$ strictly increases at each event.

\para{Terminal states with two positive logits}
The first crossing to a nonpositive logit requires a move on the other prompt at a state with $0<z\le 2c$. The other logit is $S/4-z$. For $t\ge0$ the mass $\sigma(t)^2(1-\sigma(t)^2)$ lies between $e^{-t}/8$ and $2e^{-t}$. The chance of the opposing move in event time is thus at most $16\exp(3-S/4)$. Summing over both prompts and all future events bounds the loss probability by
\[
 \min\{1,32(1+4/h)e^{3-S/4}\}.
\]
Use zero as lower bound.

\para{One nonpositive logit}
Write $z\le0\le y$ for the ordered logits. The smaller prompt's event probability is at most $8 e^{2z+y}$. On continuing along the larger prompt, $2z+y$ decreases by at least $h/2$ per event. The chance of never switching is at least
\[
 \max\{0,1-8(1+2/h)e^{2z+y}\}.
\]
Use this as a lower bound on loss, with one as upper bound. The same continuation bounds apply to the one-dimensional recursion for an uninterrupted lead, where all branches off the axis are assigned value zero.

\para{Arithmetic and independent checks}
The fast implementation folds the state by exchange symmetry and uses a triangular truncation in $S$. It carries separate endpoints and a floating-point safety allowance. For the enclosures relied on here we also used a separate all-integer calculation on a square with boundary $\max(U,V)\ge W$. It enumerates all six-bit strings and uses the two bounds above. On the logit grid of spacing $1/(4D)$, powers of the exponential are enclosed by outward integer products of a rational Taylor interval of degrees 87 and 88, with denominator $2^{448}$. At each state the lower numerator uses lower masses times lower successor values and is divided by an upper sum of masses. The upper value reverses these choices, with outward rounding to multiples of $2^{-128}$. The denominator lower bound is checked to be positive. Induction down the acyclic grid proves coverage for every path, including arbitrary earlier switches. For $m=1$ the resulting interval is
\[
 [0.7179271950973236996,\ 0.7179271950973236997].
\]
For the one-prompt probability a separate integer calculation uses independent descending intervals for $e^{-U}$ and $e^{-3U/4}$, 416 fractional bits for powers and 224 for probabilities. At $m=65536$ it gives
\[
 [2.1331548751728,\ 2.1331548751729]\times10^{-27}.
\]

\para{Integer enclosures for the largest two-dimensional problems}
A third integer calculation folds at $U=V$ and stops at $U+V\ge224$. It bounds the exponential grid using degrees 95 and 96 and outward rounding on a $2^{-576}$ grid. For each logit the five masses are enclosed by $[w_j,w_j+1]2^{-E}$ with a common exponent and integer $w_j$. Both inequalities are checked in exact integer arithmetic, together with the fact that $\sum_j w_j$ lies between $2^{62}-5$ and $2^{63}-32$. To combine two prompts use the smaller exponent and right-shift the corresponding mantissas of the other, rounding down. An upper endpoint of one unit above each shifted lower bound still suffices. With the ten shifted lower bounds denoted by $v_j$, the new lower value is rounded down from $\sum v_j L_j/(\sum v_j+10)$ and the upper one up from $\sum(v_j+1)U_j/\sum v_j$, capped at one. Here $L_j,U_j$ denote successor probability endpoints in units of $1/(2^{64}-1)$. The sum checks ensure all products and accumulated numerators including ceiling offsets fit in unsigned 128 bits. For $m=1024$ the resulting interval is
\[
 [91531683357,91531683542]/(2^{64}-1).
\]
The enclosure includes histories with intervening switches.

\subsection{The decay-rate prediction also holds with frozen image features}\label{sec:digits}
On frozen nonlinear features the geometry predicts how fast activity decays on paths where a target prompt receives no active group, with correlation $0.99880$ between predicted and observed exponents on 122 targets. The choice of update rule also changes how often such paths occur. We used the official training split of the UCI optical digit data \citep{digits} to train a 64-unit ReLU encoder and ten-way classifier on 3,823 images. Test digit accuracy was $95.60\%$. A fixed permutation of the test split supplied 1,796 of its 1,797 images as 449 disjoint sets of four. Each set defines two prompts with two images each. A response must give both parity bits correctly. We trained a fresh shared 64-dimensional readout from zero on the two prompts in each set and evaluated those same prompts. This tests the mechanism on externally learned features, with no claim of generalization for the new tasks.

Let $g_i$ be an image's hidden preactivation, $f_i=(g_i)_+$ and $A$ a fixed random matrix with entries of standard deviation $1/8$. The first logit uses normalized $f_i$. For second image $j$ the logit uses the normalized positive part of $g_j+0.35s f_i A$, with $s\in\{-1,1\}$ the generated first bit in signed form. Target signs convert these to correct-minus-incorrect differences. Thus an incorrect first bit changes the gradient of the second. All four target differences per set admitted a common separator numerically, with the smallest computed normalized margin $0.1465$.

\begin{figure}[!t]
 \centering
 \paperfigure{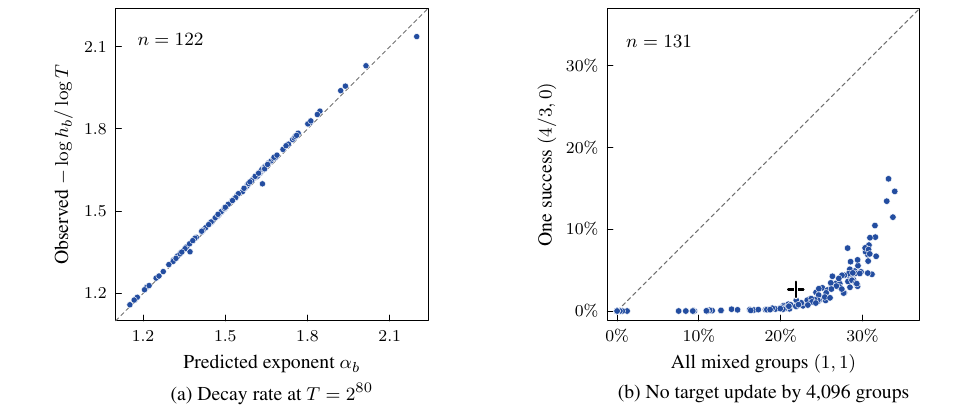}{.866\linewidth}
 \caption{(a) Each point compares the predicted exponent with the average measured over paths without a target update. The 122 eligible targets have at least ten such paths under weights $(1,1)$. (b) For each of the 131 high-risk targets, the axes give the frequency of an update on the other prompt alone, as in Table~\ref{tab:digit}. The cross marks the paired mean. The dashed lines indicate equality. Targets from the same four-image set can be dependent.}\label{fig:digits}
\end{figure}

Compare $M=3$, $\eta=1$ and weights $(1,1)$ or $(4/3,0)$. At $p=1/4$ both have exactly the same $W(p)$ and hence the same initial expected update on each prompt. With two unit differences on the other prompt, $\rho_{\{g\}}$ is just their average. Figure~\ref{fig:digits} shows the predicted exponents and the observed frequencies. Before simulating, compute the deficit term in \eqref{eq:diagnosis} with $\ell=k=1$. The 131 of 898 targets scoring at least $1.15$ form the fixed high-risk set. For each rule and four-image set, we generated 4,096 paths.

\begin{table}[!ht]
 \centering
 \caption{\textbf{Image task.} The first column of results is the frequency that the target received no active group while the other prompt received at least one, on the same 131 targets. Success metrics use all 898 prompts. Parenthetic rows use independent literal sampling with 512 paths per set.}\label{tab:digit}
 \begin{tabular}{lrccc}
 \toprule
 Weights & Groups & No target event & $\pass{1}$ & $\pass{256}$\\
 \midrule
 $(1,1)$& 4,096 & 0.21842 & 0.95046 & 0.95145\\
 $(4/3,0)$& 4,096 & 0.02645 & 0.97968 & 0.99532\\
 $(1,1)$ (literal)& 4,096 & 0.21999 & 0.95031 & 0.95130\\
 $(4/3,0)$ (literal)& 4,096 & 0.02620 & 0.97967 & 0.99532\\
 \bottomrule
 \end{tabular}
\end{table}

At 256 groups the second rule had lower single-attempt accuracy, $0.91046$ versus $0.92360$. It had higher $\pass{256}$, $0.98812$ versus $0.94851$. The single-attempt ranking subsequently reversed. The threshold result is compatible with a cost to learning speed. The two rules also differ in conditional update variance. Matching the initial mean alone cannot isolate all finite-time effects.

\begin{samepage}
\para{Long-horizon stress test}
A geometric clock representing $2^{80}$ raw groups, far outside a practical training budget, gave no path without a target event, in the sense of Table~\ref{tab:digit}, for either rule's targets with $\alpha_b\le0.85$. With $(1,1)$, 122 of the 131 high-risk targets had at least ten such paths. Averaging $-\log h_b/\log T$ on those paths within each eligible target gave median absolute error $0.01313$, 95th percentile $0.01866$ and maximum $0.06144$ against \eqref{eq:diagnosis}. The correlation was $0.99880$. The selection threshold excludes nine targets and is part of the registered analysis.
\par\end{samepage}

Eight high-risk targets had no such path observed. A follow-up conditional calculation put their finite-horizon probabilities between about $3.4\times10^{-9}$ and $1.3\times10^{-4}$ in point estimates. One target with a large positive-transfer term in \eqref{eq:diagnosis} had no such path observed under either rule. Appendix~\ref{sec:numerics} explains the follow-up estimator. A decay exponent determines whether activity is summable away from ties. It is a poor proxy for the probability of reaching the relevant trajectory.

\subsection{Independent checks of the image experiment}
The main implementation stores the six logits corresponding to two target prefixes and one wrong prefix per prompt. Its matrix of inner products implements vector updates exactly in real arithmetic. The literal check uses a new random stream, all 64 parameters, three sampled responses, and explicit differences of score means for every raw group.

For the follow-up conditional calculation, draw the next wait with the total event probability $(h_g+h_b)/2$. At each event within the horizon, force an active group of the retained prompt $g$ from its conditional distribution and multiply the path weight by $h_g/(h_g+h_b)$. The expected product, with zero weight for paths without any event, is the desired finite-time no-target probability by conditioning on the embedded choices. Stop early if the product falls below $10^{-60}$, with that much absolute error at most. We used 32 independent blocks of 512 paths per target. On the fixed high-risk set the conditional estimates average $0.21829$ at 4,096 groups and $0.21232$ at $2^{80}$. The corresponding direct event-clock estimates are $0.21842$ and $0.21257$. For the eight zero-observation targets, effective sample sizes $(\sum w)^2/\sum w^2$ ranged from 94 to over 5,200. These are Monte Carlo diagnostics, not guarantees of relative precision in rare tails.

\subsection{Stress at equality with an additional wrong alternative}\label{ap:stress}
Take $g,b$ unit with $\ip g b=-1/2$, $u=g+b$, $h=b+g/2$ and $b'=5b/6+g/6$. At each of two positions, the correct-prefix differences are $g,g$ on the first prompt and $b,b'$ on the second. Use zero intercepts and require $00$. After a first mistake on prompt 2 use the same logits. On prompt 1 use the three logits $(\zeta\ip h w,0,0)$ after a first mistake, with $\zeta$ a feature scale local to this experiment. At the origin, conditional on a mixed pair on prompt 1, with probability $1/4$ the failed response starts incorrectly and ends with 0. Then the contrast is $5g/3-2\zeta h/3$ and its projection onto $u$ is $5/6-\zeta/2$. Direct enumeration of the 81 ordered groups checks the calculation. Note $\ip{b'}g=-1/4$ even though $b'$ is never worst on the candidate ray $g$.

With $M=2$, $\eta=1/4$, $c_1=1$, 8,192 paths per scale gave the following fractions. The backward fraction conditions on the first event using prompt 1. The last two columns refer to event index $n=8192$.
\begin{center}
\begin{tabular}{rrrr}
\toprule
$\zeta$ & Backward first step & Either probability below $1/9$ & Median $\norm{w_n/(\eta n)-u/2}$\\
\midrule
0 &0 &0 &0.000654\\
4 &0.23973 &0 &0.000712\\
12&0.24521 &0 &0.000794\\
40&0.24358 &0.14526 &0.000846\\
\bottomrule
\end{tabular}
\end{center}
At $\zeta=40$ the 95th percentile of the norm error was $0.86772$. The median alone conceals a severe delay. The normalization in event time follows from the theorem on success and Lemma~\ref{lem:clock}. As $p_i\to1$, the coefficient sum per round divided by the activity probability tends to $\eta$ since the ratio of summed token errors to sequence error tends to one. The centered event counts are negligible compared to their compensator.

\section{Recovery at the threshold can have infinite mean}\label{sec:tail}
Use the symmetric pair of \app{sec:pair} with zero initialization.

Use $N\ge2$, $c=1/N$, and standardized weights $c_j=\sqrt{j(M-j)}/M$ for fixed $M\ge2$. Start the clock just after the first mixed group. Call the other prompt the rival. Let $W$ be the number of further raw groups until the rival first receives an active group, and $R$ the number until its logit first returns to a nonnegative value. Thus $R\ge W\ge1$. These are times to first correction and to actual recovery of the initial probability $2^{-N}$.

\begin{theorem}\label{th:wait}
Let $d=\eta\sqrt{M-1}/M$ and $\alpha=\log(1+1/N)/d$. Then
\[
 \PP(W>t)\asymp t^{-\alpha},\qquad
 \PP(R>t)\asymp t^{-\alpha}\qquad(t\to\infty).
\]
A positive moment of order $b$ is finite exactly for $b<\alpha$. For $M=2$ the normalized first-correction tail has a nonconstant periodic limit in log time, given in \eqref{eq:logperiod}.
\end{theorem}
For $N=2$ and $\eta=1.2$, $M=2$ gives $\alpha=0.6758$ while $M=16$ gives $\alpha=1.3959$. The mean recovery time changes from infinite to finite even though the universal margin guarantee stays the same. Here $M$ changes the typical jump under the specified normalization.

We prove Theorem~\ref{th:wait}. Use $c=1/N$, $d=\eta\sqrt{M-1}/M$, $\lambda_0=N/(N+1)=e^{-\alpha d}$ and $A=M(N+1)/2$. The number of tokens, group size and step size are fixed here. All active jumps have length in $[d,D_0]$ for some finite $D_0$.

\subsection{First rival event}
After the first active group, construct a forced sequence of further leader events. Write $U_j$ for its coefficient after $j$ further leader moves, with $U_0$ the length of the initial move. At $(U_j,0)$ let $\pi_j$ be the conditional chance of another leader given activity and $q_j$ the raw probability of activity. From $p_1=(1+e^{-U_j})^{-N}$ and $p_2=(1+e^{U_j/N})^{-N}$, the mixed probabilities give
\[
 \pi_j=\lambda_0+O(e^{-U_j/N}),\qquad
 q_j=A e^{-U_j}(1+O(e^{-U_j/N})).
\]
In fact $1-p_1\sim N e^{-U_j}$ and $p_2\sim e^{-U_j}$. Conditional on a leader move, its length is exactly $d$ except with probability at most $C e^{-U_j}$. More than one failed response or more than one error in the failed response accounts for the exceptions.

Since $U_j\ge(j+1)d$, it follows that
\[
 U_j=jd+B_j,\quad B_j\uparrow B<\infty,\quad
 \EE e^{sB}<\infty\ (\text{every }s>0),\qquad
 A_j=\prod_{h<j}(\pi_h/\lambda_0)\longrightarrow A_\infty .
\]
For the exponential moments multiply the conditional bounds $1+C_s e^{-(j+1)d}$ for excess jumps. The $A_j$ and their reciprocals are bounded by deterministic constants, using uniform convergence of the log tail and strict positivity over the finitely many initial compact ranges.

Let $N_{\rm lead}$ count further leader events before the first rival event. Conditional on the forced path, $\PP(N_{\rm lead}=n)=\lambda_0^n A_n(1-\pi_n)$. Independently of these choices, conditional on the path, draw geometric waits $G_j$ on $\{1,2,\ldots\}$ with parameters $q_j$. Given $N_{\rm lead}=n$, $W$ is the sum through $G_n$. The geometric moment bound $\EE G_j^s\le C_s q_j^{-s}$ follows by summing the exponential tail. Applying subadditivity for $0<s\le1$ or Minkowski for $s>1$, then averaging over $B$, gives
\begin{equation}\label{eq:Wmoment}
 \EE[W^s\ind_{\{N_{\rm lead}=n\}}]\le C_s\lambda_0^n e^{snd},\qquad
 \PP(N_{\rm lead}=n)\asymp\lambda_0^n.
\end{equation}
For $n=\lceil\log(t)/d\rceil+O(1)$ the last wait exceeds $t$ with probability bounded below uniformly on the path for large $t$, since $q_n\le C e^{-nd}$. This gives $\PP(W>t)\ge c t^{-\alpha}$.

\subsection{After the first rival event}
While $z_2=V-cU<0$ and $V\ge d$ we have $z_1=U-cV\ge(1-c^2)U$. The rival-to-leader ratio given activity is comparable to $e^{(N-c)V}$ and approaches $e^{(N-c)V}/N$ as $U\to\infty$ for $V$ in any fixed bounded interval, uniformly on it. The conditional leader jump tends to $d$ in probability uniformly in this region as $U\to\infty$, by the large positive $z_1$ bound. Thus there exist $s>\alpha$, $r_0<1$ and a fixed $U_*$ such that for $U\ge U_*$,
\begin{equation}\label{eq:block}
 \EE[\ind_{\{\text{leader}\}} e^{s\Delta U}\mid U,V,\text{active}]
 \le\min\{r_0,C e^{-(N-c)V}\}.
\end{equation}
Indeed on $V\ge d$ the limiting leader probability on bounded intervals is at most $(1+e^{(N-c)d}/N)^{-1}<\lambda_0$. For large $V$ use the exponential ratio bound and bounded jumps, first restricting $s\le\alpha+1$. The raw waiting time at $(U,V)$ has $s$-moment at most $C e^{s(U-cV)}$ by the leader probability of activity in raw time.

Divide the remaining path into blocks ending with each successive rival move. In a block starting at $(u,v)$, $V=v$ until the last move. Write $r(v)$ for the right side of \eqref{eq:block}. Iterating that bound shows that after $j$ consecutive leader moves, the weighted expectation of $e^{sU}$ on this event is at most $e^{su}r(v)^j$. The moment bound on raw waits, summed by subadditivity or Minkowski, gives a block duration with $s$-moment at most $C e^{s(u-cv)}$. At the end of the block, the moment of $e^{sU}$ in the sense of its first expectation is bounded by
\[
 e^{su}\sum_{j\ge0}r(v)^j
 \le e^{su}(1+C' e^{-(N-c)v}).
\]
The final rival choice changes only $V$. The $j$th block that is reached starts at $V\ge jd$, $j\ge1$. The product of the displayed factors is bounded uniformly over the number of blocks. With durations set to zero after recovery, their $s$-moments therefore decay at least geometrically in the block number, up to a factor $C e^{s u_{\rm initial}}$. A further use of subadditivity or Minkowski bounds the entire remaining duration's $s$-moment by this same form. This argument also ensures termination, since each reached block costs at least one round. If the initial $U<U_*$, at most a bounded number of active events is needed before recovery or $U\ge U_*$, because every event increases $U+V$ by at least $d$ while $V<cU$. In that compact range all raw waits have bounded moments.

Combining the result at the first rival event with \eqref{eq:Wmoment} gives the same bound there with $R$ in place of $W$ for this $s>\alpha$. Consequently
\[
 \PP(R>t)\le C\sum_{n\ge0}\lambda_0^n\min(1,e^{snd}t^{-s})\le C' t^{-\alpha}
\]
by splitting at $(\log t)/d$. Together with $R\ge W$ and the lower bound this proves both tails and the exact moment threshold.

\subsection{A nonconstant log-periodic limit}
Let $\lambda_d=e^{-d}$ and let $Z=\sum_{j\ge0}\lambda_d^j E_j$ for independent unit exponentials independent of the forced path. Conditional on the path, $e^{-nd}\sum_{j=0}^n G_j$ converges in distribution to $Y=e^B Z/A$. For a fixed number of terms counted back from $n$ use $q_j G_j\Rightarrow E$ as $q_j\to0$ and the asymptotics of $q_j$. The omitted scaled mean is bounded by a pathwise constant times the corresponding geometric tail. With $t=e^{d(m+\theta)}$ and integer $m\to\infty$ this gives
\begin{align}
 t^\alpha\PP(W>t)&\longrightarrow F(\theta),\label{eq:logperiod}\\
 F(\theta)&=(1-\lambda_0)\sum_{j\in\mathbb Z}e^{\alpha d(\theta-j)}
 \EE\!\left[A_\infty\ind_{\{Y>e^{d(\theta-j)}\}}\right].\notag
\end{align}
Use $n=m+j$ and \eqref{eq:Wmoment} with $s>\alpha$ for domination on the negative tail and the probability bound for the positive tail. These bounds are uniform for $0\le\theta\le1$. The continuous distribution of $Z$ gives continuity of this positive periodic function. With $s_l=\alpha-2\pi\mathrm i l/d$ the $l$th Fourier coefficient, with negative sign in the transform, is
\[
 C_l=\frac{1-\lambda_0}{d\,s_l}\EE[A_\infty Y^{s_l}].
\]
This follows by integrating over one period and substituting $x=e^{d(\theta-j)}$.

For $M=2$ every jump is an integer multiple of $d$. Thus $B/d$ is integer-valued and, for $\omega=2\pi/d$,
\begin{equation}\label{eq:fourier}
 \frac{C_1}{C_0}
 = A^{\mathrm i\omega}\,
   \frac{\Gamma(1+\alpha-\mathrm i\omega)}{\Gamma(1+\alpha)}
   \frac{\alpha}{\alpha-\mathrm i\omega}\ne0 .
\end{equation}
Here $\Gamma$ denotes Euler's gamma function. To see the cancellation, the finite sum $Z_n=\sum_{j=0}^n \lambda_d^j E_j$ has distinct exponential rates $\lambda_d^{-j}$. Partial fractions of its Laplace transform express its survival function as a signed sum of exponentials with coefficients $a_{nj}$ independent of the moment order. Hence $\EE Z_n^s=\Gamma(1+s)\sum_{j=0}^n a_{nj}\lambda_d^{js}$ for $\Re s>0$. The sums agree at $s=\alpha$ and $\alpha-\mathrm i\omega$. Take limits by domination by $Z^\alpha$, which has finite expectation by the geometric weights. The gamma function has no zeros. This proves genuine oscillation at $M=2$, so a pure power with a constant prefactor would be inaccurate.

\section{Multiple correct answers and the reference margin}\label{sec:limits}

The guarantee needs the single-target assumption. If multiple sequences can be correct, even a reference solution of maximal normalized margin on every prompt can give a misleading certificate.

\begin{proposition}\label{prop:multi}
Two prompts can share the same reference answer of normalized token margin one, admit simultaneous success, and yet have positive probability of losing a prompt under \eqref{eq:group} with two responses.
\end{proposition}
\begin{proof}
Use one scalar logit $w$ for each of two independent bits in both prompts. Prompt 1 accepts $11$ and $00$, prompt 2 only $11$. Both are solved as $w\to+\infty$, and using $11$ as the reference gives unit differences. Take equal prompt probabilities, standardized weights and any finite initial $w$. Write $p_{\rm tok}=\sigma(w)$. A mixed group on prompt 1 with success $00$ and a failed answer containing exactly one 1 gives increment $-\eta/2$. Its probability is of order $p_{\rm tok}$ as $p_{\rm tok}\downarrow0$. On prompt 1, the opposite sign requires an $11$ success and a mixed-bit failure, with probability of order $p_{\rm tok}^3$. On prompt 2 a positive step has probability of order $p_{\rm tok}^2$. These are all possible active moves. Conditional on the next active group, the probability of any move other than the negative one is $O(p_{\rm tok})$ for small $p_{\rm tok}$. Along consecutive negative moves $p_{\rm tok}$ decays geometrically in event time, so the infinite product for continuing indefinitely is strictly positive. Every finite prefix of that path also has positive probability. There $w\to-\infty$, prompt 1 succeeds and prompt 2 fails.
\end{proof}
Here the verifier is correct. Reference-token separability fails to describe the gradient of the total mass of the accepted set. A certificate for natural language tasks would have to handle that set or justify why the correct-path dynamics reduce to a unique target.

\end{document}